\documentclass[11pt]{article}

\usepackage[preprint]{acl}

\usepackage{times}
\usepackage{latexsym}

\usepackage[T1]{fontenc}

\usepackage[utf8]{inputenc}

\usepackage{microtype}

\usepackage{inconsolata}

\usepackage{graphicx}

\usepackage{booktabs}
\usepackage{amsmath}
\usepackage{amssymb}
\usepackage{amsthm}
\newtheorem{proposition}{Proposition}
\newtheorem{corollary}{Corollary}
\newtheorem{lemma}{Lemma}
\usepackage{multirow}
\usepackage{float}
\usepackage{array}
\usepackage{algorithm}
\usepackage{tikz}
\usetikzlibrary{arrows.meta,positioning,patterns}

\usepackage{enumitem}
\usepackage{algpseudocode}
\usepackage[most]{tcolorbox}

\newtcolorbox{bluebox}{
  colback=blue!3!white,
  colframe=blue!60!black,
}

\usepackage{amssymb}

\makeatletter
\let\originalfnsymbol\@fnsymbol
\renewcommand{\@fnsymbol}[1]{%
  \ifnum#1=1\relax
    \ensuremath{\ddagger}%
  \else
    \originalfnsymbol{#1}%
  \fi
}
\makeatother

\newcommand{\epcr}{\textsc{EPCR}}
\newcommand{\cache}{\mathcal{C}}
\newcommand{\reachop}{\operatorname{reach}}
\newcommand{\readop}{\operatorname{read}}
\newcommand{\simop}{\operatorname{sim}}
\newcommand{\parhead}[1]{\par\vspace{3.6pt}\noindent\textbf{#1}\par\nobreak\vskip2pt\noindent\ignorespaces}

\title{Edit-Path Cache Repair for Long-Context Editing}

\author{
  Hanling Tian\textsuperscript{1}\thanks{Part of work was done at Shanghai Jiao Tong University.}%
  \hspace{0.5em}
  Xuehao Cui\textsuperscript{1}%
  \hspace{0.5em}
  Kaishen Wang\textsuperscript{1}%
  \hspace{0.5em}
  Xiaolin Huang\textsuperscript{2}\thanks{Corresponding authors.}%
  \hspace{0.5em}
  Heng Huang\textsuperscript{1}\footnotemark[2]
  \\[0.3em]
  \textsuperscript{1}University of Maryland, College Park
  \quad
  \textsuperscript{2}Shanghai Jiao Tong University
  \\[0.15em]
  {\normalsize\texttt{\{hanling,cedrus,kaishen,heng\}@umd.edu}}
  \quad
  {\normalsize\texttt{xiaolinhuang@sjtu.edu.cn}}
}

\begin{document}
{\hypersetup{linkcolor=black}\maketitle}

\begin{abstract}
Long-context inference reuses a prefetched key--value (KV) cache, yet the context is often edited after the cache is built. We study \emph{edited-cache repair}, which updates the cache after an in-place edit so that generation matches full recomputation. Position repair realigns the reused states with their new positions, but they still encode the pre-edit prefix. We call this failure \emph{residual causal staleness}. When the edited fact is consumed far downstream, generation returns the pre-edit answer. The staleness travels along an \emph{edit path} from the entry right after the edit, through the states that consume the edited fact, to the question that reads them. We show that it enters a state through attention to the edited text and reaches generation through the attention paid to that state. We propose \emph{Edit-Path Cache Repair} (\epcr{}), a training-free method that replays the entry and then the downstream windows that the edit reaches and generation reads, in causal order. On two public multi-hop editing benchmarks, \epcr{} outperforms position repair and selective recomputation for insertion, deletion, and replacement, averaging 94\% agreement with full recomputation on MQuAKE. It holds at 31k tokens, is the only method strong for both near and far dependencies, and updates the cache 4.4--6.6$\times$ faster than full recomputation. Our code is available at \url{https://github.com/BlueBlood6/EPCR}.
\end{abstract}

\section{Introduction}
\label{sec:introduction}

KV caching is central to efficient autoregressive inference. Once a long prompt has been prefetched, decoding reuses its cached keys and values rather than recomputing the context~\citep{vaswani2017attention}. In practice, the context can still change after the cache is built. Imagine that an agent updates a record in its working memory, a retrieval system replaces an outdated passage, or a user corrects an earlier fact in a long conversation. Such edits often affect only a few tokens, while the cache spans the entire context. Full recomputation is exact but forfeits the savings of cache reuse precisely when prefill is most expensive. Recomputing a 31k-token prompt for a 7B model on a single GPU takes 6.5 seconds, even if the edit spans a handful of tokens.

\begin{figure*}[t]
\centering
\includegraphics[width=\textwidth]{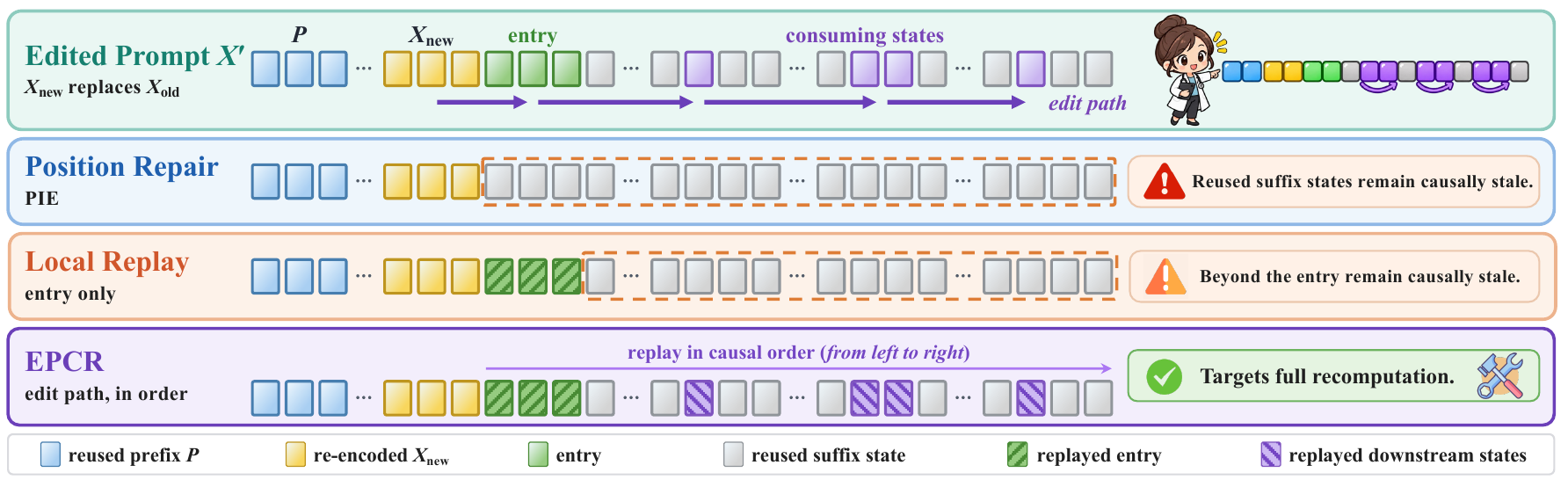}
\caption{An edit reaches the answer along the edit path, through the entry and the states that consume the edited fact. Position repair leaves this path stale, local replay repairs only its entry, and \epcr{} repairs it in causal order.}
\label{fig:overview}
\end{figure*}

Edited caches first require structural repair. Insertions and deletions shift suffix tokens, so RoPE keys must be aligned with their new positions~\citep{su2024roformer}. PIE~\citep{pie} repairs this positional inconsistency. Yet a cached state is also computed from its preceding context. A reused suffix state may occupy the correct edited position while still encoding the old prefix, as illustrated in Fig.~\ref{fig:overview}. We call this remaining failure \emph{residual causal staleness}. When the edit matters downstream, position repair alone matches full recomputation on only 23--51\% of multi-hop prompts (Tab.~\ref{tab:main}), with most errors reverting to the pre-edit answer.  We study this setting as a task of its own, \emph{edited-cache repair}, where a prefetched cache must be updated after an in-place edit. This raises the central question of this paper:

\vspace{-2pt}
\begin{bluebox}
\textit{\textbf{Q:} Which few cache states must be replayed after an edit so that generation matches full recomputation?}
\end{bluebox}
\vspace{-2pt}

Answering it requires deciding \emph{where} to repair and \emph{in which order}. The effect of an edit travels along a path. The reused span right after the edit, the \emph{entry}, is read by every later state and may still carry removed content after a replacement or deletion. Downstream, some states \emph{consume} the edited fact, for instance the next hop of a reasoning chain, and the \emph{question} at the end reads them. Order matters as much as location because a correctly chosen state recomputed on a stale prefix can read the old fact back in. We call this path the \emph{edit path}. The central observation of this paper is that repair succeeds when it covers the whole path and follows its order, and fails when it covers only part of it.

Position repair fixes the layout and leaves every state on the path stale, while local replay repairs the entry and never reaches the consuming states. Selective recomputation methods~\citep{yao2025cacheblend,wang2026prophetkv} were built for retrieval-augmented generation, where independently prefilled chunks are composed and no single edit causes the staleness, and their scores do not refer to the edited text. On an edited cache, KV-deviation selection recomputes the tokens next to the edit, where the cache changes most, and misses the states that consume the edit downstream; query-attention selection recomputes the states the question reads, whether or not the edit changed them.

We propose \textbf{Edit-Path Cache Repair} (\epcr{}), which repairs the whole edit path in causal order. Since the staleness originates from a single edit, we identify the edit path from both ends: the edit must \emph{reach} a downstream position, and generation must \emph{read} it. \epcr{} turns these two conditions into a selector that needs no recomputation of the suffix. It first replays the entry so that later repairs read an updated prefix. It then scores each downstream window by reach and read. Reach, the embedding similarity of the window to the edited text, marks where the content of the edit arrives, such as a record that repeats an edited entity. Read, the attention that the final prompt token pays to the window on the entry-repaired cache, marks what generation uses. Their product keeps the windows that both carry the edited content and are read by generation. \epcr{} replays the highest-scoring windows from left to right. It is training-free and handles all three edit types, using new text for insertion/replacement and removed text for deletion.

On MQuAKE~\citep{zhong2023mquake} and RippleEdits~\citep{cohen2024ripple}, two public multi-hop editing benchmarks, \epcr{} reproduces full recomputation far more often than position repair and selective recomputation for all three operations, on 90--97\% of MQuAKE prompts with both Qwen2.5-7B and Llama-3.1-8B. It holds up to 31k tokens and wherever the consuming states lie, and it is the only method strong for dependencies both near and far from the edit. Ablations show that repair must follow the edit path. A stale entry lets the removed fact reach the answer, and out-of-order replay sharply lowers fidelity. \epcr{} updates the cache 4.4--6.6$\times$ faster than full recomputation. Our main contributions can be summarized as follows:
\begin{itemize}[leftmargin=1em, itemsep=0pt, topsep=2pt]
  \item We formulate \emph{edited-cache repair} as a distinct task, where a single in-place edit makes a contiguous prefetched cache stale and full recomputation defines the target.
  \item We identify \emph{residual causal staleness} and characterize the \emph{edit path} through which it reaches generation. We show that staleness enters a state through attention to the edited text, affects generation through the attention paid to that state, and must be repaired in causal order.
  \item We propose \epcr{}, a training-free method that repairs the entry first, selects downstream windows the edit \emph{reaches} and generation \emph{reads}, and replays them in causal order with a single procedure for insertion, deletion, and replacement.
  \item On two public editing benchmarks, \epcr{} consistently outperforms position repair and published selective-recomputation methods and updates the cache 4.4--6.6$\times$ faster than full recomputation. Ablations show that both entry repair and causal-order replay are necessary.
\end{itemize}

\section{Related Work}
\label{sec:related-work}

\paragraph{KV cache reuse for efficient inference.}
Serving systems reuse cached keys and values instead of recomputing the context. PagedAttention~\citep{kwon2023pagedattention}, ChunkAttention~\citep{ye2024chunkattention}, and SGLang~\citep{zheng2024sglang} organize and share cache blocks across requests. Prompt Cache~\citep{gim2024promptcache} reuses precomputed prompt modules, while CacheGen~\citep{liu2024cachegen} compresses caches for transfer. StreamingLLM~\citep{xiao2023streamingllm}, H2O~\citep{zhang2023h2o}, and SnapKV~\citep{li2024snapkv} retain tokens that attention relies on. For retrieval-augmented generation, RAGCache~\citep{jin2024ragcache}, EPIC~\citep{hu2025epic}, CacheClip~\citep{yang2025cacheclip}, and KV Packet~\citep{chen2026kvpacket} reuse or compose caches of independently prefilled documents. Because composed chunks lack attention to one another, selective recomputation restores part of the missing interaction. CacheBlend~\citep{yao2025cacheblend} recomputes tokens with large KV deviations, while ProphetKV~\citep{wang2026prophetkv} recomputes tokens attended to by the user query. These works establish KV cache reuse as an important inference primitive for serving, sharing, compression, retention, and retrieval. They reuse unchanged cached context or compose independently prefetched chunks, whereas edited-cache repair starts from a contiguous cache made stale by a single in-place edit.

\paragraph{Edited-cache repair.}
Mid-context editing is especially subtle for decoder-only models with RoPE~\citep{su2024roformer}, because insertions and deletions shift the suffix to new positions and make reused suffix keys positionally inconsistent. PIE~\citep{pie}, a pioneering cache-editing method for code assistants, repairs this inconsistency by correcting the RoPE rotations of reused keys, and it preserves code completion quality while avoiding recomputation. In code completion the edited identifier is usually consumed near the edit, so a valid layout already reproduces most completions. When the edited fact is consumed far downstream, as in multi-hop reasoning, the reused states still encode the pre-edit prefix and decide the answer. \citet{li2026notes} likewise finds that decisions read downstream note tokens rather than the edited span. Replaying a local window after the edit refreshes the entry but does not reach the states that consume the edited fact. Concurrently, EditLocal~\citep{mao2026contiguity} replays this window, which suits dependencies near the edit but not those far downstream. \epcr{} treats position repair as a prerequisite and addresses this residual causal staleness by repairing the entry and the downstream windows on the edit path in causal order, so that each window reads a repaired entry rather than inheriting its staleness, toward the behavior of full recomputation.

\section{Edited-Cache Repair}
\label{sec:problem}

\subsection{Task Definition}
\label{sec:task}

Let $X=(x_1,\ldots,x_n)$ be a prompt whose KV cache $\cache(X)$ has already been prefetched. An edit is represented as $e=(\tau,l,r,X_{\rm old},X_{\rm new})$, where $\tau\in\{\mathrm{insert},\mathrm{delete},\mathrm{replace}\}$ removes the span $X_{\rm old}=X_{l:r}$ and puts $X_{\rm new}$ in its place. We write the original prompt as
\begingroup
\setlength{\abovedisplayskip}{6pt}
\setlength{\belowdisplayskip}{6pt}
\begin{equation}
X=P\circ X_{\rm old}\circ S,
\end{equation}
\endgroup
where $P$ is the unchanged prefix and $S$ is the unchanged suffix. After the edit, the prompt becomes
\begingroup
\setlength{\abovedisplayskip}{6pt}
\setlength{\belowdisplayskip}{6pt}
\begin{equation}
X'=P\circ X_{\rm new}\circ S.
\end{equation}
\endgroup
Insertions have $X_{\rm old}=\emptyset$, deletions have $X_{\rm new}=\emptyset$, and replacements have both spans nonempty. The repair receives $\cache(X)$, the edit $e$, and $X'$, and returns a cache for $X'$ from which the model generates. Its reference is $\cache^\star$, the cache that full recomputation builds on $X'$.

The old cache splits into three parts. The prefix states depend only on $P$ and are reused unchanged. The states of $X_{\rm old}$ are removed and $X_{\rm new}$ is encoded under the prefix. The suffix states keep their tokens but were computed under the pre-edit prefix $P\circ X_{\rm old}$, and they shift position whenever $|X_{\rm new}|\neq|X_{\rm old}|$. Position repair~\citep{pie} rotates the shifted keys to their new positions, and the resulting cache $\cache_0$ has the right layout, but its suffix states still encode the pre-edit prefix.

Repair aims to make $\cache_0$ generate like $\cache^\star$ while recomputing only a small part of $X'$, which keeps most of the savings of cache reuse. Let $\mathsf{R}^{\uparrow}(\cache,\mathcal{I})$ recompute the intervals $\mathcal{I}$ from left to right on $\cache$, with $\mathsf{R}$ for a single interval. With a budget of $B$ replayed tokens, edited-cache repair seeks
 \begin{equation}
 \min_{\mathcal{I}:\,|\mathcal{I}|\le B}
 D\big(G(\mathsf{R}^{\uparrow}(\cache_0,\mathcal{I})),\,G(\cache^\star)\big),
 \label{eq:objective}
 \end{equation}
where $D$ compares outputs generated from the two caches. The question is which few states suffice.

\subsection{Causal Staleness \& Edit Path}
 \label{sec:staleness}

Each cached state is a function of its prefix, so an edit can change only the states after it. For a suffix position $i$, the residual
\begingroup
\setlength{\abovedisplayskip}{5pt}
\setlength{\belowdisplayskip}{5pt}
\begin{equation}
\Delta_i=\cache^\star_i-(\cache_0)_i
\end{equation}
\endgroup
is residual causal staleness. Generation does not depend on every $\Delta_i$ equally. The effect of the edit reaches the output through three segments. The first is the \emph{entry}, the reused span right after the edit, which every later state reads. The second is the set of states that \emph{consume} the edited fact downstream, and the third is the \emph{question} at the end of the prompt, which reads them and produces the answer. We call the positions through which $\Delta$ travels from the edit to generation the \emph{edit path}, which is shown in Fig.~\ref{fig:overview}.

Repairing this path faces two difficulties. The consuming states can lie far downstream, and a state replayed before its prefix is repaired reads the old fact back in. Repair must therefore choose where to replay and replay in causal order. Propositions~\ref{prop:entry}--\ref{prop:order} show where staleness enters a state, which stale states reach generation, and why the order matters.

\parhead{Where Staleness Enters?}We analyze one attention head. A position $j$ with query $q_j$ attends to the positions $u\le j$ with weights $A_{j\to u}\propto\exp(q_j^\top k_u/\sqrt d)$, where keys carry their rotary position encoding, and outputs $o_j=\sum_u A_{j\to u}v_u$.

For a suffix position $j$, let $o^0_j$ and $o^\star_j$ be its outputs in the original prefill and under full recomputation. In these computations, $j$ puts attention mass $\beta_j$ on $X_{\rm old}$ and $\alpha_j$ on $X_{\rm new}$, with attention-weighted value means $\bar v^{\rm old}_j$ and $\bar v^{\rm new}_j$ over these spans and $\bar v^0_j$ and $\bar v^\star_j$ over the other positions up to $j$.

\begin{proposition}[Decomposition of staleness]
\label{prop:entry}
For every layer, head, and suffix position $j$,
\begingroup
\setlength{\abovedisplayskip}{8pt}
\setlength{\belowdisplayskip}{8pt}
\begin{equation}
\begin{split}
o^\star_j-o^0_j={}&\alpha_j\big(\bar v^{\rm new}_j-\bar v^\star_j\big)-\beta_j\big(\bar v^{\rm old}_j-\bar v^0_j\big)\\
&+\big(\bar v^\star_j-\bar v^0_j\big).
\end{split}
\label{eq:first-layer}
\end{equation}
\endgroup
In the first layer, the last term depends on the edit only through the length change $|X_{\rm new}|-|X_{\rm old}|$ and vanishes when the edit preserves length.
\end{proposition}

The proof in App.~\ref{app:proofs} splits the attention of $j$ into the edited span and the remaining positions. Since the next-layer keys and values of $j$ depend on these outputs, Eq.~\ref{eq:first-layer} shows how $\Delta_j$ arises layer by layer. The first two terms are the edit entering $j$ directly, in proportion to the attention $j$ now pays to the new text and paid to the removed text. The last term is inherited from the states $j$ reads and, in the first layer, reduces to the positional shift. Staleness thus originates where attention reaches the edited text and spreads through attention. After a deletion or replacement, every suffix state keeps the removed content with weight $\beta_j$, and when the entry stays stale this residue carries the pre-edit answer to generation (Sec.~\ref{sec:mechanism}). On MQuAKE, attention to the edited text concentrates on the entry in the first layers and on the consuming records higher in the network, as shown in App.~\ref{app:layers}.

\parhead{What Reaches Generation?}A stale state matters only through the states that read it. In one head, let $\|\Delta_u\|=\|k^\star_u-k_u\|+\|v^\star_u-v_u\|$ measure how far the key and value cached at $u$ are from those of full recomputation.
\begin{proposition}[Read-weighted staleness]
\label{prop:read}
For a query $q$, let $A^\star_u$ and $o^\star$ be its attention and output over the fully recomputed keys and values and $o$ its output over the cached ones. Then
\begingroup
\setlength{\abovedisplayskip}{4pt}
\setlength{\belowdisplayskip}{4pt}
\begin{equation}
\|o^\star-o\|\le\kappa\sum_{u}A^\star_u\|\Delta_u\|,
\label{eq:read-bound}
\end{equation}
\endgroup
where $\kappa$ depends on $q$, the spread of the values, and the size of the key staleness.
\end{proposition}

The proof in App.~\ref{app:proofs} bounds the change of the softmax weights and gives $\kappa$ explicitly.
\begin{corollary}[Edit-path score]
\label{cor:path}
Replaying a set $T$ of positions leaves the states outside $T$ unchanged, so their contribution to Eq.~\ref{eq:read-bound} is $\kappa\sum_{u\notin T}A^\star_u\|\Delta_u\|$. Among all sets of $B$ positions, this sum is smallest for the $B$ positions with the largest $A^\star_u\|\Delta_u\|$.
\end{corollary}

By Proposition~\ref{prop:entry}, $\|\Delta_u\|$ arises where attention reaches the edited text, directly or through the states $u$ reads, so $A^\star_u\|\Delta_u\|$ is the weight of the edit path through $u$. \epcr{} estimates $A^\star_u$ by read, which ranks positions nearly as $A^\star_u$ does, as shown in App.~\ref{app:read-entry}. The positions in $T$ are recomputed, and what they retain depends on the prefix they are recomputed from.

\begin{figure*}[t]
\centering
\includegraphics[width=\textwidth]{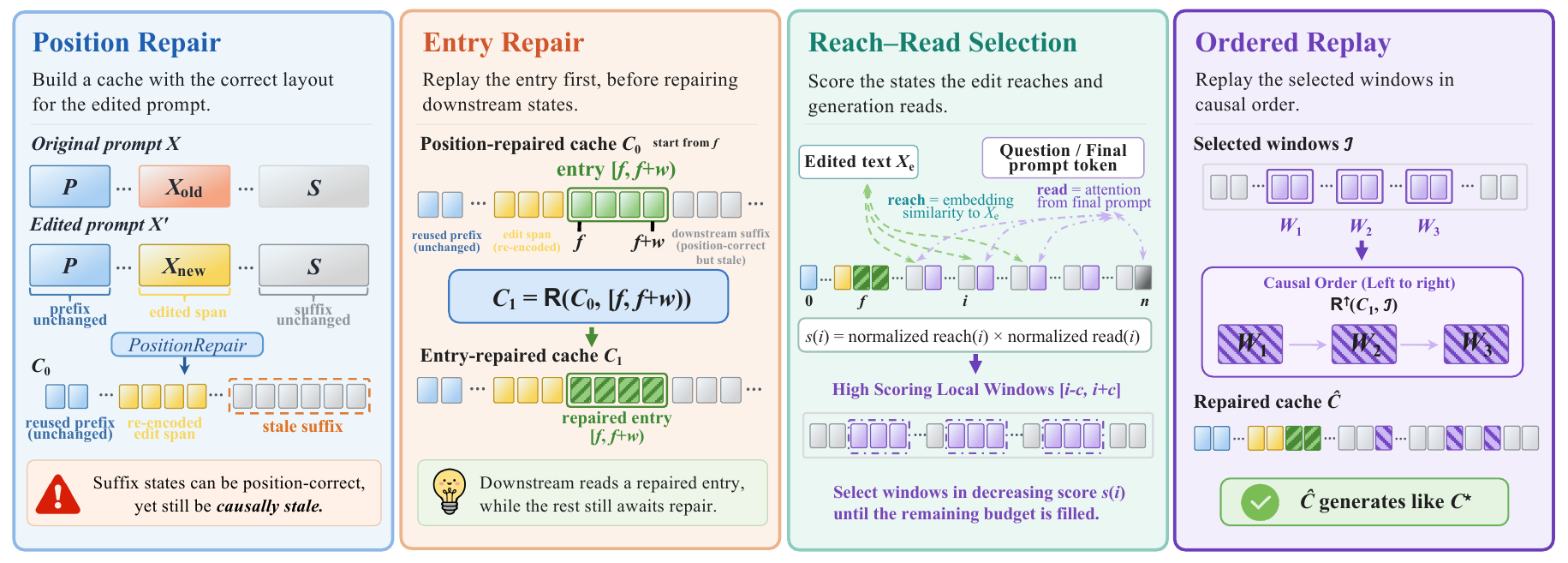}
\caption{\epcr{} repairs the edit path. After position repair (1), it replays the entry right after the edit (2), scores downstream windows by their similarity to the edited text and the attention generation pays to them on the entry-repaired cache (3), and replays the selected windows from left to right (4). Colors follow Fig.~\ref{fig:overview}.}
\label{fig:method}
\end{figure*}

\parhead{Why Order Matters?}For cache $\cache$ and position $i$, let $F_i(\cache)$ be the state of $i$ recomputed from the states of $\cache$ before it.
\begin{proposition}[Ordered replay]
\label{prop:order}
Let $T=I_1\cup\dots\cup I_k$ with $I_1<\dots<I_k$, and let $\widehat{\cache}$ be the cache after replaying these intervals in increasing order.
(i) Every replayed state is consistent with its final prefix,
\begingroup
\setlength{\abovedisplayskip}{4pt}
\setlength{\belowdisplayskip}{4pt}
\begin{equation}
\widehat{\cache}_i=F_i(\widehat{\cache})\quad\text{for all } i\in T,
\label{eq:consistent}
\end{equation}
\endgroup
so replaying any $I_a$ again leaves $\widehat{\cache}$ unchanged.
(ii) Every other order recomputes some $i\in T$ from states at positions $u<i$ in $T$ that are overwritten afterwards.
\end{proposition}

Out of order, a consuming state is recomputed on a prefix that still carries the old fact and keeps that dependency in the final cache. The proof and a single-pass implementation of increasing-order replay are in App.~\ref{app:proofs}.

\subsection{Edit-Path Cache Repair}
\label{sec:method}

\epcr{} turns this analysis into a repair that follows the edit path forward. It cleans the entry, spends the remaining budget where the path weight is largest, and replays the selected states in causal order (Fig.~\ref{fig:method}, Alg.~\ref{alg:epcr}).

\parhead{Entry Repair (Prop.~\ref{prop:entry})}Every later state reads the entry, which still encodes the pre-edit prefix. \epcr{} therefore repairs it first, so that everything recomputed afterwards reads a repaired entry. With $f$ the first reused position after the edit, it replays $[f,f+w)$ and obtains
\begingroup
\setlength{\abovedisplayskip}{6pt}
\setlength{\belowdisplayskip}{6pt}
\begin{equation}
\cache_1=\mathsf{R}(\cache_0,[f,f+w)).
\end{equation}
\endgroup
The entry spans $w=\rho B$ tokens, a fixed share $\rho$ of the replay, and the remaining tokens go to the downstream path.

\parhead{Reach--Read Selection (Prop.~\ref{prop:entry}, \ref{prop:read}, Cor.~\ref{cor:path})}Reach finds where edit enters downstream states, and read estimates $A^\star$ which ranks the path weight. 

Reach scores how closely position $i$ shares the content of the edited text $X_e$, from the similarity of their input embeddings $\psi$, normalized per token,
\begingroup
\setlength{\abovedisplayskip}{8pt}
\setlength{\belowdisplayskip}{8pt}
\begin{equation}
\reachop(i)=\big[\simop\big(\psi(X'_i),\,\bar\psi(X_e)\big)\big]_+,
\end{equation}
\endgroup
where $\bar\psi(X_e)$ is the normalized mean of $\psi$ over $X_e$ and $\simop$ is cosine similarity. Proposition~\ref{prop:entry} shows that the edit enters a state through its attention to the edited text. Beyond the entry, this attention falls on the states that share the edited content, as App.~\ref{app:layers} shows, and reach locates them without reading stale states.

Read measures how strongly generation reads position $i$ through the attention of the final prompt token $n$ on the entry-repaired cache, averaged over the $H$ heads of the last $L$ layers $\mathcal{L}$,
\begingroup
\setlength{\abovedisplayskip}{8pt}
\setlength{\belowdisplayskip}{8pt}
\begin{equation}
\readop(i)=\frac{1}{|\mathcal{L}|H}\sum_{\ell\in\mathcal{L}}\sum_{h} A^{\ell,h}_{n\to i}(\cache_1).
\end{equation}
\endgroup
Replaying position $i$ recomputes the window $[i-c,i+c]$, so both signals are averaged over this window. Each is then scaled by its maximum, and their product is the score
\begingroup
\setlength{\abovedisplayskip}{8pt}
\setlength{\belowdisplayskip}{8pt}
\begin{equation}
s(i)=\frac{\overline{\reachop}(i)}{\max_j\overline{\reachop}(j)}\cdot\frac{\overline{\readop}(i)}{\max_j\overline{\readop}(j)}.
\label{eq:score}
\end{equation}
\endgroup
\epcr{} takes positions in decreasing $s(i)$ and adds each window whose merge with the chosen windows still fits in the remaining $B-w$ tokens.

\begin{algorithm}[t]
\caption{Edit-Path Cache Repair}
\label{alg:epcr}
\begin{algorithmic}[1]
\Require $X,X'$, edit $e$, cache $\cache(X)$, budget $B$
\State $\cache_0 \gets \operatorname{PositionRepair}(\cache(X),X')$
\State $w\gets\rho B$; \quad
       $\cache_1\gets\mathsf{R}(\cache_0,[f,f+w))$
\State $X_e\gets X_{\rm new}$ if $X_{\rm new}\neq\emptyset$, else $X_{\rm old}$
\State $s(i)\gets\operatorname{Reach-Read}(i;X_e,\cache_1)$ for all $i\ge f$
\State $\mathcal I\gets\emptyset$
\For{$i$ in decreasing $s(i)$}
    \State $\mathcal I'\gets
    \operatorname{merge}(\mathcal I\cup\{[i-c,i+c]\})$
    \State \textbf{if} $|\mathcal I'|\le B-w$ \textbf{then}
    $\mathcal I\gets\mathcal I'$
\EndFor
\State \Return $\mathsf{R}^{\uparrow}(\cache_1,\mathcal I)$
\end{algorithmic}
\end{algorithm}

At a tight budget each signal alone falls short. Reach alone favors positions that resemble the edit whether or not generation reads them, and read alone spreads replay over positions the question attends to, including states the edit left unchanged. The product keeps a position only when both hold.

\parhead{Ordered Replay (Prop.~\ref{prop:order})}\epcr{} replays selected windows $\mathcal{I}$ left to right,
\begingroup
\setlength{\abovedisplayskip}{6pt}
\setlength{\belowdisplayskip}{6pt}
\begin{equation}
\widehat{\cache}=\mathsf{R}^{\uparrow}(\cache_1,\mathcal{I}),
\end{equation}
\endgroup
so each window reads the repaired entry and every repaired window before it. One forward pass with a mask that exposes each selected token to its left-to-right prefix computes the same states.

\section{Experiments}
\label{sec:experiments}

\subsection{Setup}
\label{sec:setup}

\noindent\textbf{Data.}
Served from a prefetched cache, an in-context knowledge edit~\citep{zheng2023ike} becomes a cache edit, so multi-hop editing benchmarks test whether the repaired cache propagates the edit as full recomputation does. We use two public ones, MQuAKE~\citep{zhong2023mquake} (663 single-edit cases) and RippleEdits~\citep{cohen2024ripple} (861 compositional cases), and place each edited fact and its consuming facts among other facts in a prompt of about 5.8k tokens that ends with the question. As in PIE~\citep{pie}, generation continues from the end of the edited prompt. The details and setup of both datasets are in App.~\ref{app:data}.
\vspace{0.2em}

\noindent\textbf{Models and metric.}
We use Qwen2.5-7B-Instruct~\citep{yang2024qwen25} and Llama-3.1-8B-Instruct~\citep{dubey2024llama}, and Qwen2.5-Coder-7B~\citep{hui2024qwen25coder} on the position-controlled data of Sec.~\ref{sec:length} and the code edits of Sec.~\ref{app:code}. Since repair aims to make the cache generate like full recomputation, the metric is \emph{match-full}, the fraction of prompts on which the repaired cache generates the same output as full recomputation. App.~\ref{app:metrics} gives its exact definition and the decoding setup.
\vspace{0.2em}

\noindent\textbf{Baselines.}
All methods start from the same position-repaired cache, encode the edited tokens, and replay in causal order. \textbf{PIE}~\citep{pie} performs position repair only. \textbf{Entry} replays the 32 tokens after the edit, and \textbf{Tail} the last $B$ tokens of the prompt. \textbf{CacheBlend}~\citep{yao2025cacheblend} selects the tokens whose keys and values deviate most from those of the edited prompt, and \textbf{ProphetKV}~\citep{wang2026prophetkv} those that receive the most attention from the question. Both replay windows around the selected tokens and share the replay budget $B$. App.~\ref{app:baselines} and~\ref{app:impl} give the details of the baselines and of \epcr{}.

\subsection{Main Results}
\label{sec:main}

As shown in Tab.~\ref{tab:main}, \epcr{} reproduces full recomputation far more often than any baseline. At 4.8\% budget for main experiments, it averages .97 on Qwen2.5-7B and .92 on Llama-3.1-8B over the three operations, 27 and 33 points above the strongest baseline. The lead is largest on replacement, where the pre-edit fact is both removed and contradicted. The gap widens where the edit changes the answer of full recomputation. On these prompts \epcr{} stays at .91--.98, while position repair falls to .18 on average. App.~\ref{app:models} shows the same on the more recent Qwen3-8B~\citep{yang2025qwen3} and the larger Qwen2.5-14B, where \epcr{} reaches .93--.97 and leads every baseline.

\begin{table}[h]
\centering
\small
\renewcommand{\arraystretch}{1.03}
\begin{tabular}{@{}l@{\hspace{6pt}}ccc@{\hspace{12pt}}ccc@{}}
\toprule
& \multicolumn{3}{c}{Qwen} & \multicolumn{3}{c}{Llama} \\
\cmidrule(lr){2-4}\cmidrule(lr){5-7}
Method & Ins. & Del. & Rep. & Ins. & Del. & Rep. \\
\midrule
\multicolumn{7}{l}{\textit{All prompts}} \\
PIE & .407 & .507 & .348 & .282 & .484 & .231 \\
Entry & .404 & .513 & .351 & .281 & .505 & .229 \\
Tail & .460 & .504 & .370 & .428 & .528 & .303 \\
CacheBlend & .424 & .537 & .424 & \underline{.554} & .664 & .371 \\
ProphetKV & \underline{.569} & \underline{.891} & \underline{.617} & .371 & \underline{.777} & \underline{.424} \\
\epcr{} & \textbf{.961} & \textbf{.974} & \textbf{.964} & \textbf{.900} & \textbf{.943} & \textbf{.908} \\
\midrule
\multicolumn{7}{l}{\textit{Edit adopted}} \\
PIE & .158 & .288 & .047 & .153 & .387 & .053 \\
Entry & .158 & .290 & .047 & .151 & .407 & .053 \\
Tail & .214 & .274 & .078 & .296 & .446 & .134 \\
CacheBlend & .184 & .330 & .165 & \underline{.486} & .617 & .232 \\
ProphetKV & \underline{.395} & \underline{.868} & \underline{.452} & .229 & \underline{.749} & \underline{.297} \\
\epcr{} & \textbf{.979} & \textbf{.981} & \textbf{.965} & \textbf{.908} & \textbf{.965} & \textbf{.910} \\
\bottomrule
\end{tabular}
\caption{Match-full on MQuAKE at a 4.8\% budget. The upper block covers all 663 prompts per column, and the lower block keeps the prompts on which full recomputation produces the edited answer (425 / 424 / 425 on Qwen, 490 / 491 / 491 on Llama).}
\label{tab:main}
\end{table}
\vspace{-0.4em}

On RippleEdits, \epcr{} is again first on every operation in Tab.~\ref{tab:ripple}, 27 and 23 points above the strongest baseline on insertion and replacement, and App.~\ref{app:ripple} shows that it keeps a 23-point lead on replacement at a 2\% budget.

\begin{table}[t]
\centering
\small
\setlength{\tabcolsep}{12pt}
\begin{tabular}{lccc}
\toprule
Method & Ins. & Del. & Rep. \\
\midrule
PIE & .340 & .850 & .367 \\
Entry & .341 & .906 & .369 \\
Tail & .455 & .840 & .433 \\
CacheBlend & .475 & .911 & .595 \\
ProphetKV & \underline{.652} & \underline{.951} & \underline{.633} \\
\epcr{} & \textbf{.919} & \textbf{.981} & \textbf{.859} \\
\bottomrule
\end{tabular}
\caption{Match-full on RippleEdits with Qwen2.5-7B at a 4.8\% budget.}
\label{tab:ripple}
\end{table}

\vspace{0.3em}
\noindent\textbf{Replay budget.}
Tab.~\ref{tab:budget} shows that a small budget suffices, because \epcr{} spends its replay on the edit path. On Qwen replacement it reaches .964 with 4.8\% replay, above every baseline given 20\%, and still .870 at 2\%, where it leads on all six model--operation settings, see Tab.~\ref{tab:app-more}.

\begin{table}[t]
\centering
\small
\setlength{\tabcolsep}{5pt}
\begin{tabular}{lccccc}
\toprule
Replay budget & 1\% & 2\% & 4.8\% & 8\% & 20\% \\
\midrule
CacheBlend & .367 & .392 & .424 & .471 & .523 \\
ProphetKV & .395 & .486 & .617 & .741 & .864 \\
\epcr{} & \textbf{.633} & \textbf{.870} & \textbf{.964} & \textbf{.970} & \textbf{.964} \\
\bottomrule
\end{tabular}
\caption{Match-full on Qwen replacement across replay budgets. PIE is .348 at every budget. \epcr{} at 8\% and 20\% differs on only 4 of 663 prompts.}
\label{tab:budget}
\end{table}

\vspace{0.3em}
\noindent\textbf{Update time.} The repair keeps most of the savings of cache reuse. In Tab.~\ref{tab:time}, \epcr{} updates the cache 4.4$\times$ faster than full recomputation at 5.8k tokens and 6.6$\times$ faster at 31k, as fast as ProphetKV and faster than CacheBlend, whose deviation probe runs over the whole prompt. Its selection, an embedding lookup over the suffix and one single-token forward pass, adds 42--133 ms, and its entry adds 31--45 ms. App.~\ref{app:time} times every method.

\begin{table}[h]
\centering
\small
\setlength{\tabcolsep}{8pt}
\begin{tabular}{lccc}
\toprule
Update time (ms) & 5.8k & 16k & 31k \\
\midrule
Full recomputation & 841 & 2781 & 6462 \\
PIE & 41 & 57 & 72 \\
CacheBlend & 263 & 773 & 1789 \\
ProphetKV & 185 & 473 & 1040 \\
\epcr{} & 190 & 444 & 977 \\
\; \textit{speed-up over full} & 4.4$\times$ & 6.3$\times$ & 6.6$\times$ \\
\bottomrule
\end{tabular}
\caption{Cache-update time on one RTX A6000 GPU (Qwen2.5-7B, MQuAKE replacement, 4.8\% budget). Selective methods replay all windows in one pass.}
\label{tab:time}
\end{table}

Beyond the context length, the position of the edit also affects the speed-up. To test whether late edits erase it, we re-time \epcr{} with the edit at different positions. On 31k-token prompts, it remains 1.7--6.4$\times$ faster for edits at 25--90\% of the prompt while keeping its fidelity, as shown in Tab.~\ref{tab:app-edit-position}.

\begin{table}[h]
\centering
\small
\setlength{\tabcolsep}{8pt}
\begin{tabular}{lcccc}
\toprule
Edit position & 25\% & 50\% & 75\% & 90\% \\
\midrule
Speed-up & 6.4$\times$ & 5.5$\times$ & 3.7$\times$ & 1.7$\times$ \\
Match-full & .925 & .950 & .925 & .950 \\
\bottomrule
\end{tabular}
\caption{Speed-up of \epcr{} over full recomputation and its match-full at 31k tokens as the edit moves through the prompt, with 4.8\% of the suffix replayed (RTX A6000, Qwen2.5-7B, MQuAKE replacement).}
\label{tab:app-edit-position}
\end{table}

\subsection{Repair Must Cover the Path, in Order}
\label{sec:mechanism}

Tab.~\ref{tab:mechanism} shows why \epcr{} works. Repairing only the entry or only the question stays within 15 points of PIE, the consuming states and the question together recover most prompts, and the full path recovers the rest. Replaying the entry, the consuming records at their known positions, and the question reaches .86--.94 with about 2.2\% replay, which shows how directly these three segments determine the output. \epcr{} finds them on its own, exceeds this reference on Qwen, and covers all three on 95--100\% of prompts, while ProphetKV covers the entry on 58--65\% and CacheBlend the consuming records on 33\% of Qwen prompts, with the full breakdown in App.~\ref{app:mquake-results}.

\begin{table}[h]
\centering
\small
\setlength{\tabcolsep}{4pt}
\begin{tabular}{@{}lccc@{\hspace{8pt}}ccc@{}}
\toprule
& \multicolumn{3}{c}{Repaired} & \multicolumn{3}{c}{Qwen} \\
\cmidrule(lr){2-4}\cmidrule(lr){5-7}
Policy & E & C & Q & Ins. & Del. & Rep. \\
\midrule
PIE & & & & .407 & .507 & .348 \\
Entry & \checkmark & & & .404 & .513 & .351 \\
Tail & & & \checkmark & .460 & .504 & .370 \\
Known positions$^\dagger$ & \checkmark & \checkmark & & .430 & .808 & .623 \\
\quad + question & \checkmark & \checkmark & \checkmark & .861 & .920 & .872 \\
\epcr{} w/o entry repair & & \checkmark & \checkmark & .953 & .819 & .858 \\
\epcr{} & \checkmark & \checkmark & \checkmark & .961 & .974 & .964 \\
\midrule
\multicolumn{7}{@{}l}{\textit{Same selection, different replay order}} \\
\multicolumn{4}{@{}l}{right to left from $\cache_0$, entry last} & .744 & .668 & .664 \\
\multicolumn{4}{@{}l}{entry first, windows separately} & .762 & .858 & .780 \\
\multicolumn{4}{@{}l}{entry first, left to right} & .967 & .965 & .964 \\
\bottomrule
\end{tabular}
\caption{Match-full on Qwen2.5-7B at a 4.8\% budget (Llama-3.1-8B in App.~\ref{app:mquake-results}). The top block marks the segments each policy repairs, the entry (E), the consuming states (C), and the question (Q). The bottom block replays the windows \epcr{} selects in three orders (separate run). $^\dagger$Uses the annotated record positions.}
\label{tab:mechanism}
\end{table}

\noindent\textbf{The entry carries the removed fact.}
Entry repair matters most after a deletion or replacement, because the entry still encodes the removed fact. Without it, \epcr{} loses 11--19 points on these operations in Tab.~\ref{tab:mechanism}. Tab.~\ref{tab:preedit} shows that 76--79\% of the Qwen failures (56--65\% on Llama) return the pre-edit answer, well above the 29\% and 17\% at which full recomputation itself does. Entry repair removes most of these failures. After an insertion the original prompt holds no removed fact, and entry repair changes the result by at most one point.

\begin{table}[h]
\centering
\small
\setlength{\tabcolsep}{3.5pt}
\begin{tabular}{llccc}
\toprule
& & \multicolumn{2}{c}{Failures (share pre-edit)} & Full \\
\cmidrule(lr){3-4}
& & w/o entry & \epcr{} & pre-edit \\
\midrule
\multirow{3}{*}{Qwen} & Ins. & 31 (29\%) & 26 (27\%) & 29\% \\
& Del. & 120 (76\%) & 17 (29\%) & 29\% \\
& Rep. & 94 (79\%) & 24 (38\%) & 29\% \\
\midrule
\multirow{3}{*}{Llama} & Ins. & 60 (30\%) & 66 (35\%) & 17\% \\
& Del. & 116 (56\%) & 38 (50\%) & 17\% \\
& Rep. & 184 (65\%) & 61 (46\%) & 17\% \\
\bottomrule
\end{tabular}
\caption{Prompts on which the repair disagrees with full recomputation, with the share returning the pre-edit answer (663 prompts per row, 4.8\% budget). The last column is the pre-edit rate of full recomputation.}
\label{tab:preedit}
\end{table}

\vspace{0.3em}
\noindent\textbf{Order.}
The bottom of Tab.~\ref{tab:mechanism} keeps the selected windows fixed and changes only the order. Replaying them right to left with the entry last loses 22--42 points, and replaying each window alone on the entry-repaired cache loses 11--27 points, because a window is then recomputed before, or without, the repaired states it reads.

\vspace{0.3em}
\noindent\textbf{Reach.}
With the same 32-token entry, reach lifts read alone at tight budgets, from .357 to .511 on Qwen replacement at 1\% and by 7--21 points on Llama at 2\%, see Tab.~\ref{tab:app-selector}. App.~\ref{app:alias} shows that \epcr{} still leads every baseline when the consuming records name the edited entity only by an alias.

\subsection{Robustness}
\label{sec:length}

\noindent\textbf{Position of the dependency.}
\epcr{} holds wherever the consuming states sit, as Tab.~\ref{tab:records} shows. As the consuming records of MQuAKE move from 65\% to 92\% of the prompt, it stays at .86--.99 and leads the strongest baseline in all 18 cells, by up to 50 points. On our position-controlled data, with a single consuming record anywhere from 50\% to 99\% of the prompt, position repair and entry replay recover no prompt, while \epcr{} restores every prompt on Qwen2.5-Coder-7B and Qwen2.5-7B and leads on Llama-3.1-8B, see Tab.~\ref{tab:position}. App.~\ref{app:data} details how this data is built, and App.~\ref{app:position} breaks the results down by position.

\begin{table}[h]
\centering
\small
\setlength{\tabcolsep}{5pt}
\begin{tabular}{@{}llccc@{}}
\toprule
& & \multicolumn{3}{c}{Position of the consuming records} \\
\cmidrule(l){3-5}
& & 65\% & 80\% & 92\% \\
\midrule
\multirow{3}{*}{Qwen} & Ins. & .968 / .529 & .946 / .543 & .968 / .652 \\
 & Del. & .991 / .869 & .955 / .891 & .977 / .914 \\
 & Rep. & .986 / .588 & .946 / .561 & .959 / .701 \\
\cmidrule(l){1-5}
\multirow{3}{*}{Llama} & Ins. & .860 / .633 & .910 / .480 & .932 / .548 \\
 & Del. & .941 / .756 & .937 / .756 & .950 / .819 \\
 & Rep. & .891 / .394 & .891 / .394 & .941 / .484 \\
\bottomrule
\end{tabular}
\caption{\epcr{} / strongest baseline on MQuAKE as the consuming records move through the prompt (221 prompts per cell, 4.8\% budget).}
\label{tab:records}
\end{table}

\begin{table}[h]
\centering
\small
\setlength{\tabcolsep}{9pt}
\begin{tabular}{lccc}
\toprule
& Coder & Qwen & Llama \\
Record at & .50--.96 & .96--.99 & .96--.99 \\
\midrule
PIE / Entry & .000 & .000 & .000 \\
Tail & .177 & .750 & .250 \\
CacheBlend & .312 & .417 & .698 \\
ProphetKV & .948 & \textbf{1.000} & .833 \\
\epcr{} & \textbf{1.000} & \textbf{1.000} & \textbf{.865} \\
\bottomrule
\end{tabular}
\caption{Match-full on position-controlled data, with the consuming record at the given share of the prompt (96 prompts per column).}
\label{tab:position}
\end{table}

\noindent\textbf{Near the edit.}
On LongBench~\citep{bai2024longbench} (four QA tasks, 493 prompts), the answer is read from the edited record itself, see Tab.~\ref{tab:regimes} and App.~\ref{app:data}. Entry repair alone recovers most of these prompts, so Entry and CacheBlend, which always covers the entry, reach .90--.92, while ProphetKV falls to .80 at 1\%. On MQuAKE, where the fact is consumed far downstream, Entry and CacheBlend fall to .35--.42, below ProphetKV. \epcr{} covers both ends and is first or within one prompt of first in every column. On the code edits of Sec.~\ref{app:code}, where position repair alone already recovers most completions, it matches the strongest baseline.

\begin{table}[h]
\centering
\small
\setlength{\tabcolsep}{4pt}
\begin{tabular}{lcccccc}
\toprule
& \multicolumn{3}{c}{LongBench (local)} & \multicolumn{3}{c}{MQuAKE (far)} \\
\cmidrule(lr){2-4}\cmidrule(lr){5-7}
Budget & 1\% & 2\% & 4.8\% & 1\% & 2\% & 4.8\% \\
\midrule
Entry & .897 & \textbf{.913} & .915 & .345 & .350 & .351 \\
CacheBlend & \underline{.909} & \underline{.911} & .915 & .367 & .392 & .424 \\
ProphetKV & .799 & .888 & \underline{.917} & \underline{.395} & \underline{.486} & \underline{.617} \\
\epcr{} & \textbf{.921} & \underline{.911} & \textbf{.925} & \textbf{.633} & \textbf{.870} & \textbf{.964} \\
\bottomrule
\end{tabular}
\caption{Match-full on Qwen2.5-7B with the edited fact read at the edit (LongBench) or far downstream (MQuAKE replacement). PIE is .507 and .348.}
\label{tab:regimes}
\vspace{-1em}
\end{table}

\vspace{0.3em}
\noindent\textbf{Longer contexts and repeated edits.}
Across 5.8k, 16k, and 31k tokens, Tab.~\ref{tab:length} shows that \epcr{} stays at .90--.97 and leads the strongest baseline in all 18 cells. On the multi-session conversations of LoCoMo~\citep{maharana2024locomo}, 11k--21k tokens long with one evidence turn edited, \epcr{} is first in every setting and 6--18 points above the strongest baseline, see App.~\ref{app:locomo}. Over sequences of two to four edits, each repaired on the previously repaired cache, it stays at .93 or above and leads at every step, see App.~\ref{app:multi}.

\begin{table}[h]
\centering
\small
\setlength{\tabcolsep}{5pt}
\begin{tabular}{@{}llccc@{}}
\toprule
& & \multicolumn{3}{c}{Context length} \\
\cmidrule(l){3-5}
& & 5.8k & 16k & 31k \\
\midrule
\multirow{3}{*}{Qwen} & Ins. & .961 / .569 & .949 / .736 & .956 / .775 \\
 & Del. & .974 / .891 & .949 / .908 & .974 / .911 \\
 & Rep. & .964 / .617 & .953 / .795 & .959 / .819 \\
\cmidrule(l){1-5}
\multirow{3}{*}{Llama} & Ins. & .900 / .554 & .916 / .603 & .914 / .650 \\
 & Del. & .943 / .777 & .938 / .819 & .956 / .851 \\
 & Rep. & .908 / .424 & .943 / .471 & .943 / .588 \\
\bottomrule
\end{tabular}
\caption{\epcr{} / strongest baseline on MQuAKE by context length (663 prompts per cell, 4.8\% budget).}
\label{tab:length}
\end{table}

\subsection{Gap between Llama and Qwen}
\label{app:llama}

On MQuAKE, \epcr{} averages .92 match-full on Llama-3.1-8B and .97 on Qwen2.5-7B, as shown in Tab.~\ref{tab:main}. Our analysis traces this gap to two likely factors, the layers that read averages and the stronger sensitivity of Llama to the staleness that remains. The selection itself covers the whole edit path about equally often, on 98.4\% of Llama prompts and 98.8\% of Qwen prompts, as shown in Tab.~\ref{tab:app-coverage}.

One factor is the layers that read averages. The attention to the consuming records peaks at layer 14 of 32 on Llama but at layers 17--20 of 28 on Qwen, as shown in Tab.~\ref{tab:app-layers}, so the last four layers that read averages lie further from this peak on Llama. Read indeed ranks positions less like $A^\star$ on Llama, as shown in Tab.~\ref{tab:app-llama}, and averaging the last eight layers raises Llama by up to 3.5 points while Qwen stays within one point. This suggests that the best read layers depend on the model, and the main experiments keep one setting for both.

Another factor is how strongly each model reacts to the staleness that remains. Without entry repair, replacement loses 18.6 points on Llama and 10.6 on Qwen, as shown in Tab.~\ref{tab:mechanism} and Tab.~\ref{tab:app-mechanism}, and 46\% of the Llama failures of \epcr{} return the pre-edit answer, against 38\% on Qwen, as shown in Tab.~\ref{tab:preedit}. This suggests that Llama falls back on the old fact more readily when part of the path stays stale.

\begin{table}[h]
\centering
\small
\setlength{\tabcolsep}{5pt}
\begin{tabular}{@{}llccc@{}}
\toprule
& & Rank corr. & \multicolumn{2}{c}{Match-full, read from} \\
\cmidrule(l){4-5}
& & read vs.\ $A^\star$ & last 4 layers & last 8 layers \\
\midrule
\multirow{3}{*}{Qwen} & Ins. & .950 & .956 & .958 \\
& Del. & .983 & .968 & .962 \\
& Rep. & .980 & .967 & .965 \\
\midrule
\multirow{3}{*}{Llama} & Ins. & .912 & .903 & .938 \\
& Del. & .975 & .949 & .955 \\
& Rep. & .971 & .917 & .937 \\
\bottomrule
\end{tabular}
\caption{Rank correlation between read and $A^\star$ (200 prompts per setting) and match-full of \epcr{} with read from the last four or eight layers (663 prompts per setting, separate run), on MQuAKE at a 4.8\% budget.}
\label{tab:app-llama}
\end{table}

\subsection{Code Edits}
\label{app:code}

PIE~\citep{pie} targets code assistants and is evaluated on RepoBench~\citep{liu2023repobench}, where a model completes the next line of a Python file after one statement is inserted, deleted, or replaced. In this original setting, the edited statement rarely changes what the next line should be. Position repair alone therefore reproduces most completions, and \epcr{} still matches or exceeds every method, as shown in Tab.~\ref{tab:code}. Code edits matter more when they propagate, since a change to a definition must reach every later line that uses it. To test this case, we rename a function, class, variable, or parameter that the next line uses at its definition only, in the same files. The completion then needs the new name, while the stale cache still holds the old one, much as the consuming records of MQuAKE still encode the pre-edit fact. On these definition--use edits, \epcr{} reaches .895, 7.3 points above PIE and 2.0 above the strongest baseline. Even in the setting that position repair was designed for, repairing the edit path pays off once the edit is consumed downstream.

\begin{table}[h]
\centering
\small
\begin{tabular*}{0.8\columnwidth}{@{\extracolsep{\fill}}lcc@{}}
\toprule
& RepoBench & Definition--use \\
& statements & edits \\
\midrule
Prompts & 1710 & 152 \\
PIE & .937 & .822 \\
Entry & .940 & .855 \\
Tail & \underline{.945} & \underline{.875} \\
CacheBlend & .939 & .849 \\
ProphetKV & .943 & \underline{.875} \\
\epcr{} & \textbf{.948} & \textbf{.895} \\
\bottomrule
\end{tabular*}
\caption{Match-full with Qwen2.5-Coder-7B on the RepoBench statement edits used by PIE and on the definition--use edits we build from the same files.}
\label{tab:code}
\end{table}

\vspace{-1em}
\section{Conclusion}

We formulated edited-cache repair as a distinct task, where an in-place edit leaves reused KV states causally stale even after their positions are corrected. We identified the edit path through which this staleness reaches generation and showed why repair must follow the path in causal order to avoid reintroducing stale information during subsequent replay. Based on this analysis, we proposed \epcr{}, a training-free method that repairs the entry and selects downstream windows using reach and read signals. On MQuAKE and RippleEdits, \epcr{} consistently outperforms position repair and selective recomputation across insertion, deletion, and replacement. It remains effective for both near and far dependencies and contexts up to 31k tokens, while updating the cache 4.4--6.6$\times$ faster than full recomputation. These results show that efficient cache repair requires restoring causal dependencies, not merely correcting token positions.

\section*{Limitations}

\epcr{} is designed for full-attention decoders, where each token has a separate key--value cache entry. State-space models such as Mamba~\citep{gu2023mamba} and models with linear-attention layers instead maintain recurrent states that summarize the preceding context. Hybrid models combine these states with attention caches. Extending edit-path repair to these architectures is a promising direction for future work, particularly in identifying how edits propagate through recurrent states and developing efficient ways to update them without recomputing the entire suffix.

\section*{Ethical Considerations}

All experiments build on public benchmarks and involve no personal data. \epcr{} reproduces the output of full recomputation and introduces no model behavior of its own.

\bibliography{custom}

@inproceedings{vaswani2017attention,
  title = {Attention Is All You Need},
  author = {Vaswani, Ashish and Shazeer, Noam and Parmar, Niki and Uszkoreit, Jakob and Jones, Llion and Gomez, Aidan N. and Kaiser, {\L}ukasz and Polosukhin, Illia},
  booktitle = {Advances in Neural Information Processing Systems},
  volume = {30},
  year = {2017},
  publisher = {Curran Associates, Inc.},
  url = {https://papers.nips.cc/paper/7181-attention-is-all-you-need}
}

@article{su2024roformer,
  title = {{RoFormer}: Enhanced Transformer with Rotary Position Embedding},
  author = {Jianlin Su and Murtadha Ahmed and Yu Lu and Shengfeng Pan and Wen Bo and Yunfeng Liu},
  journal = {Neurocomputing},
  volume = {568},
  pages = {127063},
  year = {2024},
  doi = {10.1016/j.neucom.2023.127063}
}

@inproceedings{pie,
  title = {Let the Code {LLM} Edit Itself When You Edit the Code},
  author = {He, Zhenyu and Zhang, Jun and Luo, Shengjie and Xu, Jingjing and Zhang, Zhi and He, Di},
  booktitle = {International Conference on Learning Representations},
  year = {2025},
  url = {https://proceedings.iclr.cc/paper_files/paper/2025/hash/9530635032b95cea9585bd800d308300-Abstract-Conference.html}
}

@inproceedings{kwon2023pagedattention,
  title = {Efficient Memory Management for Large Language Model Serving with {PagedAttention}},
  author = {Kwon, Woosuk and Li, Zhuohan and Zhuang, Siyuan and Sheng, Ying and Zheng, Lianmin and Yu, Cody Hao and Gonzalez, Joseph E. and Zhang, Hao and Stoica, Ion},
  booktitle = {Proceedings of the 29th Symposium on Operating Systems Principles},
  series = {SOSP '23},
  pages = {611--626},
  year = {2023},
  publisher = {Association for Computing Machinery},
  address = {New York, NY, USA},
  doi = {10.1145/3600006.3613165},
  isbn = {9798400702297}
}

@inproceedings{gim2024promptcache,
  title = {Prompt Cache: Modular Attention Reuse for Low-Latency Inference},
  author = {Gim, In and Chen, Guojun and Lee, Seung-seob and Sarda, Nikhil and Khandelwal, Anurag and Zhong, Lin},
  booktitle = {Proceedings of Machine Learning and Systems},
  volume = {6},
  year = {2024},
  url = {https://proceedings.mlsys.org/paper_files/paper/2024/hash/a66caa1703fe34705a4368c3014c1966-Abstract-Conference.html}
}

@inproceedings{zheng2024sglang,
  title = {{SGLang}: Efficient Execution of Structured Language Model Programs},
  author = {Zheng, Lianmin and Yin, Liangsheng and Xie, Zhiqiang and Sun, Chuyue and Huang, Jeff and Yu, Cody Hao and Cao, Shiyi and Kozyrakis, Christos and Stoica, Ion and Gonzalez, Joseph E. and Barrett, Clark and Sheng, Ying},
  booktitle = {Advances in Neural Information Processing Systems},
  volume = {37},
  year = {2024},
  doi = {10.52202/079017-2000},
  url = {https://papers.nips.cc/paper_files/paper/2024/hash/724be4472168f31ba1c9ac630f15dec8-Abstract-Conference.html}
}

@inproceedings{xiao2023streamingllm,
  title = {Efficient Streaming Language Models with Attention Sinks},
  author = {Xiao, Guangxuan and Tian, Yuandong and Chen, Beidi and Han, Song and Lewis, Mike},
  booktitle = {International Conference on Learning Representations},
  year = {2024},
  url = {https://proceedings.iclr.cc/paper_files/paper/2024/hash/5e5fd18f863cbe6d8ae392a93fd271c9-Abstract-Conference.html}
}

@inproceedings{yao2025cacheblend,
  title = {{CacheBlend}: Fast Large Language Model Serving for {RAG} with Cached Knowledge Fusion},
  author = {Yao, Jiayi and Li, Hanchen and Liu, Yuhan and Ray, Siddhant and Cheng, Yihua and Zhang, Qizheng and Du, Kuntai and Lu, Shan and Jiang, Junchen},
  booktitle = {Proceedings of the Twentieth European Conference on Computer Systems},
  series = {EuroSys '25},
  year = {2025},
  publisher = {Association for Computing Machinery},
  address = {New York, NY, USA},
  doi = {10.1145/3689031.3696098},
  isbn = {9798400711961}
}

@inproceedings{ye2024chunkattention,
  title = {{ChunkAttention}: Efficient Self-Attention with Prefix-Aware {KV} Cache and Two-Phase Partition},
  author = {Ye, Lu and Tao, Ze and Huang, Yong and Li, Yang},
  booktitle = {Proceedings of the 62nd Annual Meeting of the Association for Computational Linguistics (Volume 1: Long Papers)},
  year = {2024},
  month = aug,
  publisher = {Association for Computational Linguistics},
  address = {Bangkok, Thailand},
  doi = {10.18653/v1/2024.acl-long.623},
  url = {https://aclanthology.org/2024.acl-long.623}
}

@article{jin2024ragcache,
  title = {{RAGCache}: Efficient Knowledge Caching for Retrieval-Augmented Generation},
  author = {Jin, Chao and Zhang, Zili and Jiang, Xuanlin and Liu, Fangyue and Liu, Shufan and Liu, Xuanzhe and Jin, Xin},
  journal = {ACM Transactions on Computer Systems},
  volume = {44},
  number = {1},
  pages = {2:1--2:27},
  year = {2026},
  publisher = {Association for Computing Machinery},
  doi = {10.1145/3768628}
}

@inproceedings{liu2024cachegen,
  title = {{CacheGen}: {KV} Cache Compression and Streaming for Fast Large Language Model Serving},
  author = {Liu, Yuhan and Li, Hanchen and Cheng, Yihua and Ray, Siddhant and Huang, Yuyang and Zhang, Qizheng and Du, Kuntai and Yao, Jiayi and Lu, Shan and Ananthanarayanan, Ganesh and Maire, Michael and Hoffmann, Henry and Holtzman, Ari and Jiang, Junchen},
  booktitle = {Proceedings of the ACM SIGCOMM 2024 Conference},
  series = {SIGCOMM '24},
  year = {2024},
  publisher = {Association for Computing Machinery},
  address = {New York, NY, USA},
  doi = {10.1145/3651890.3672274},
  isbn = {9798400706141}
}

@inproceedings{hu2025epic,
  title = {{EPIC}: Efficient Position-Independent Caching for Serving Large Language Models},
  author = {Hu, Junhao and Huang, Wenrui and Wang, Weidong and Wang, Haoyi and Hu, Tiancheng and Qin, Zhang and Feng, Hao and Chen, Xusheng and Shan, Yizhou and Xie, Tao},
  booktitle = {Proceedings of the 42nd International Conference on Machine Learning},
  year = {2025},
  publisher = {PMLR},
  url = {https://proceedings.mlr.press/v267/hu25j.html}
}

@inproceedings{zhang2023h2o,
  title = {{H2O}: Heavy-Hitter Oracle for Efficient Generative Inference of Large Language Models},
  author = {Zhang, Zhenyu and Sheng, Ying and Zhou, Tianyi and Chen, Tianlong and Zheng, Lianmin and Cai, Ruisi and Song, Zhao and Tian, Yuandong and R\'{e}, Christopher and Barrett, Clark and Wang, Zhangyang "Atlas" and Chen, Beidi},
  booktitle = {Advances in Neural Information Processing Systems},
  volume = {36},
  year = {2023},
  publisher = {Curran Associates, Inc.},
  url = {https://proceedings.neurips.cc/paper_files/paper/2023/hash/6ceefa7b15572587b78ecfcebb2827f8-Abstract-Conference.html}
}

@inproceedings{li2024snapkv,
  title = {{SnapKV}: {LLM} Knows What You are Looking for Before Generation},
  author = {Li, Yuhong and Huang, Yingbing and Yang, Bowen and Venkitesh, Bharat and Locatelli, Acyr and Ye, Hanchen and Cai, Tianle and Lewis, Patrick and Chen, Deming},
  booktitle = {Advances in Neural Information Processing Systems},
  volume = {37},
  year = {2024},
  publisher = {Curran Associates, Inc.},
  url = {https://proceedings.neurips.cc/paper_files/paper/2024/hash/28ab418242603e0f7323e54185d19bde-Abstract-Conference.html}
}

@inproceedings{liu2023repobench,
  title = {{RepoBench}: Benchmarking Repository-Level Code Auto-Completion Systems},
  author = {Liu, Tianyang and Xu, Canwen and McAuley, Julian},
  booktitle = {International Conference on Learning Representations},
  year = {2024},
  url = {https://proceedings.iclr.cc/paper_files/paper/2024/hash/d191ba4c8923ed8fd8935b7c98658b5f-Abstract-Conference.html}
}

@inproceedings{bai2024longbench,
  title = {{LongBench}: A Bilingual, Multitask Benchmark for Long Context Understanding},
  author = {Bai, Yushi and Lv, Xin and Zhang, Jiajie and Lyu, Hongchang and Tang, Jiankai and Huang, Zhidian and Du, Zhengxiao and Liu, Xiao and Zeng, Aohan and Hou, Lei and Dong, Yuxiao and Tang, Jie and Li, Juanzi},
  booktitle = {Proceedings of the 62nd Annual Meeting of the Association for Computational Linguistics (Volume 1: Long Papers)},
  year = {2024},
  month = aug,
  publisher = {Association for Computational Linguistics},
  address = {Bangkok, Thailand},
  doi = {10.18653/v1/2024.acl-long.172},
  url = {https://aclanthology.org/2024.acl-long.172}
}

@article{yang2024qwen25,
  title = {{Qwen2.5} Technical Report},
  author = {{Qwen} and An Yang and Baosong Yang and Beichen Zhang and Binyuan Hui and Bo Zheng and Bowen Yu and Chengyuan Li and Dayiheng Liu and Fei Huang and Haoran Wei and Huan Lin and Jian Yang and Jianhong Tu and Jianwei Zhang and Jianxin Yang and Jiaxi Yang and Jingren Zhou and Junyang Lin and Kai Dang and Keming Lu and Keqin Bao and Kexin Yang and Le Yu and Mei Li and Mingfeng Xue and Pei Zhang and Qin Zhu and Rui Men and Runji Lin and Tianhao Li and Tianyi Tang and Tingyu Xia and Xingzhang Ren and Xuancheng Ren and Yang Fan and Yang Su and Yichang Zhang and Yu Wan and Yuqiong Liu and Zeyu Cui and Zhenru Zhang and Zihan Qiu},
  journal = {arXiv preprint arXiv:2412.15115},
  year = {2025},
  doi = {10.48550/arXiv.2412.15115},
  eprint = {2412.15115},
  archivePrefix = {arXiv}
}

@article{hui2024qwen25coder,
  title = {{Qwen2.5-Coder} Technical Report},
  author = {Binyuan Hui and Jian Yang and Zeyu Cui and Jiaxi Yang and Dayiheng Liu and Lei Zhang and Tianyu Liu and Jiajun Zhang and Bowen Yu and Keming Lu and Kai Dang and Yang Fan and Yichang Zhang and An Yang and Rui Men and Fei Huang and Bo Zheng and Yibo Miao and Shanghaoran Quan and Yunlong Feng and Xingzhang Ren and Xuancheng Ren and Jingren Zhou and Junyang Lin},
  journal = {arXiv preprint arXiv:2409.12186},
  year = {2024},
  doi = {10.48550/arXiv.2409.12186},
  eprint = {2409.12186},
  archivePrefix = {arXiv}
}

@article{dubey2024llama,
  title = {The {Llama 3} Herd of Models},
  author = {{Llama Team}},
  journal = {arXiv preprint arXiv:2407.21783},
  year = {2024},
  doi = {10.48550/arXiv.2407.21783},
  eprint = {2407.21783},
  archivePrefix = {arXiv}
}

@article{chen2026kvpacket,
  title = {{KV Packet}: Recomputation-Free Context-Independent {KV} Caching for {LLM}s},
  author = {Chen, Chuangtao and Zhang, Grace Li and Yin, Xunzhao and Zhuo, Cheng and Li, Bing and Schlichtmann, Ulf},
  journal = {arXiv preprint arXiv:2604.13226},
  year = {2026},
  doi = {10.48550/arXiv.2604.13226},
  eprint = {2604.13226},
  archivePrefix = {arXiv}
}

@inproceedings{zhong2023mquake,
  title = {{MQuAKE}: Assessing Knowledge Editing in Language Models via Multi-Hop Questions},
  author = {Zhong, Zexuan and Wu, Zhengxuan and Manning, Christopher D. and Potts, Christopher and Chen, Danqi},
  booktitle = {Proceedings of the 2023 Conference on Empirical Methods in Natural Language Processing},
  year = {2023},
  month = dec,
  publisher = {Association for Computational Linguistics},
  address = {Singapore},
  doi = {10.18653/v1/2023.emnlp-main.971},
  url = {https://aclanthology.org/2023.emnlp-main.971}
}

@article{yang2025cacheclip,
  title = {{CacheClip}: Accelerating {RAG} with Effective {KV} Cache Reuse},
  author = {Yang, Bin and Leng, Qiuyu and Zeng, Jun and Wu, Zhenhua},
  journal = {arXiv preprint arXiv:2510.10129},
  year = {2025},
  doi = {10.48550/arXiv.2510.10129},
  eprint = {2510.10129},
  archivePrefix = {arXiv}
}

@inproceedings{wang2026prophetkv,
  title = {{ProphetKV}: User-Query-Driven Selective Recomputation for Efficient {KV} Cache Reuse in Retrieval-Augmented Generation},
  author = {Wang, Shihao and Chen, Jiahao and Pan, Yanqi and Huang, Hao and Hao, Yichen and Zou, Xiangyu and Xia, Wen and Qiu, Chongyang and Zhang, Wentao and Wang, Pengfei},
  booktitle = {Proceedings of the 43rd International Conference on Machine Learning},
  year = {2026},
  publisher = {PMLR},
  url = {https://openreview.net/forum?id=SwGwmKIgUb}
}

@inproceedings{zheng2023ike,
  title = {Can We Edit Factual Knowledge by In-Context Learning?},
  author = {Zheng, Ce and Li, Lei and Dong, Qingxiu and Fan, Yuxuan and Wu, Zhiyong and Xu, Jingjing and Chang, Baobao},
  booktitle = {Proceedings of the 2023 Conference on Empirical Methods in Natural Language Processing},
  publisher = {Association for Computational Linguistics},
  year = {2023},
  doi = {10.18653/v1/2023.emnlp-main.296}
}

@article{cohen2024ripple,
  title = {Evaluating the Ripple Effects of Knowledge Editing in Language Models},
  author = {Cohen, Roi and Biran, Eden and Yoran, Ori and Globerson, Amir and Geva, Mor},
  journal = {Transactions of the Association for Computational Linguistics},
  volume = {12},
  pages = {283--298},
  year = {2024},
  doi = {10.1162/tacl_a_00644}
}

@article{yang2025qwen3,
  title = {{Qwen3} Technical Report},
  author = {Yang, An and Li, Anfeng and Yang, Baosong and Zhang, Beichen and Hui, Binyuan and Zheng, Bo and Yu, Bowen and others},
  journal = {arXiv preprint arXiv:2505.09388},
  year = {2025},
  url = {https://arxiv.org/abs/2505.09388}
}

@inproceedings{gu2023mamba,
  title = {{Mamba}: Linear-Time Sequence Modeling with Selective State Spaces},
  author = {Gu, Albert and Dao, Tri},
  booktitle = {First Conference on Language Modeling},
  year = {2024},
  url = {https://openreview.net/forum?id=tEYskw1VY2}
}

@inproceedings{maharana2024locomo,
  title={Evaluating Very Long-Term Conversational Memory of {LLM} Agents},
  author={Maharana, Adyasha and Lee, Dong-Ho and Tulyakov, Sergey and Bansal, Mohit and Barbieri, Francesco and Fang, Yuwei},
  booktitle={Proceedings of the 62nd Annual Meeting of the Association for Computational Linguistics (Volume 1: Long Papers)},
  year={2024},
  url = {https://aclanthology.org/2024.acl-long.747/}
}

@article{li2026notes,
  title = {Models Take Notes at Prefill: {KV} Cache Can Be Editable and Composable},
  author = {Li, Bojie},
  journal = {arXiv preprint arXiv:2606.17107},
  year = {2026},
  doi = {10.48550/arXiv.2606.17107},
  eprint = {2606.17107},
  archivePrefix = {arXiv}
}

@article{mao2026contiguity,
  title = {Contiguity, Not Importance: Budgeted Repair of Stale {KV} Caches After Document Edits},
  author = {Mao, Mingyang and Mackey, Wyatt and Lin, Xiaomin},
  journal = {arXiv preprint arXiv:2609.17983},
  year = {2026},
  doi = {10.48550/arXiv.2609.17983},
  eprint = {2609.17983},
  archivePrefix = {arXiv}
}

@inproceedings{
tian2026injecmem,
title={Injec{MEM}: Memory Injection Attack on {LLM} Agent Memory Systems},
author={Hanling Tian and Gengyu Zhang and Zeyang Sha and Jingying Wang and Yuhang Liu and Zhehao Huang and Kun Yang and Xiaolin Huang},
booktitle={Third Conference on Language Modeling},
year={2026},
url={https://openreview.net/forum?id=VbXN1Ny912}
}

\clearpage
\appendix
\setcounter{topnumber}{3}
\setcounter{totalnumber}{4}
\renewcommand{\topfraction}{0.85}
\renewcommand{\textfraction}{0.15}
\makeatletter
\setlength{\@fptop}{0pt}
\setlength{\@fpsep}{12pt}
\setlength{\@fpbot}{0pt plus 1fil}
\makeatother

\section{Theory and Analysis}
\label{app:theory}

\subsection{Proofs}
\label{app:proofs}

\noindent\textbf{Setting.}
The model is a decoder-only Transformer with pre-normalization. Layer $\ell$ maps the hidden state $h^{\ell-1}_j$ of a position $j$ to
\begin{align*}
\tilde h^{\ell}_j&=h^{\ell-1}_j+W^\ell_O\big[o^{\ell,1}_j;\dots;o^{\ell,H}_j\big],\\
h^{\ell}_j&=\tilde h^{\ell}_j+\mathrm{MLP}^\ell\big(\mathrm{N}(\tilde h^{\ell}_j)\big),
\end{align*}
where $\mathrm{N}$ is the normalization and head $h$ computes, from $z_j=\mathrm{N}(h^{\ell-1}_j)$ at position $p_j$, the query $q_j=R(p_j)W_Qz_j$, key $k_j=R(p_j)W_Kz_j$, and value $v_j=W_Vz_j$ (biases, where present, change nothing below). The rotary matrices are orthogonal with $R(p)^\top R(p')=R(p'-p)$, so $q_j^\top k_u$ depends on $z_j$, $z_u$, and $p_u-p_j$. The cache holds $k_u$ and $v_u$ for every layer, head, and position. In $\cache_0$, the prefix and the encoded $X_{\rm new}$ are exact. A suffix position $u$ keeps the states computed from the original prompt, with keys rotated to its new position. Its first-layer key and value depend only on its token and position and are therefore exact, and its keys and values at higher layers are stale. Norms are Euclidean on vectors and operator norms on matrices.

\begin{lemma}[Mixture decomposition]
\label{lem:mixture}
Let $A$ be a probability distribution over a finite set $P$ of positions and $P=P_1\cup P_2$ a partition. With $\pi=\sum_{u\in P_1}A_u$ and, when the masses are positive, $\bar v_i=\sum_{u\in P_i}A_uv_u\big/\sum_{u\in P_i}A_u$,
\begin{equation*}
\sum_{u\in P}A_uv_u=\pi\,\bar v_1+(1-\pi)\,\bar v_2 .
\end{equation*}
\end{lemma}
\begin{proof}
Group the sum by the two parts. A part of zero mass contributes zero, and its term is omitted.
\end{proof}

\begin{lemma}[Softmax perturbation]
\label{lem:softmax}
Let $p=\mathrm{softmax}(s)$ and $p'=\mathrm{softmax}(s+\delta)$ over the same positions, with $\varepsilon=\max_u|\delta_u|$. Then (i) $e^{-2\varepsilon}p_u\le p'_u\le e^{2\varepsilon}p_u$ for every $u$, and (ii) $\|p'-p\|_1\le 2\varphi(\varepsilon)\sum_u p_u|\delta_u|$, where $\varphi(x)=(e^{2x}-1)/(2x)$ and $\varphi(0)=1$.
\end{lemma}
\begin{proof}
(i) $p'_u/p_u=e^{\delta_u}\big/\sum_w p_we^{\delta_w}$, whose numerator and denominator both lie in $[e^{-\varepsilon},e^{\varepsilon}]$.
(ii) Let $p(t)=\mathrm{softmax}(s+t\delta)$ for $t\in[0,1]$. Then $\frac{d}{dt}p_u(t)=p_u(t)\big(\delta_u-\sum_w p_w(t)\delta_w\big)$, so
\begin{align*}
\Big\|\tfrac{d}{dt}p(t)\Big\|_1&\le\sum_u p_u(t)|\delta_u|+\Big|\sum_w p_w(t)\delta_w\Big|\\
&\le 2\sum_u p_u(t)|\delta_u| .
\end{align*}
By (i) applied to $t\delta$, $p_u(t)\le e^{2t\varepsilon}p_u$. Integrating over $t$,
\vspace{-0.8em}
\begin{align*}
\|p'-p\|_1&\le 2\sum_u p_u|\delta_u|\int_0^1e^{2t\varepsilon}\,dt\\
&=2\varphi(\varepsilon)\sum_u p_u|\delta_u| .\qedhere
\end{align*}
\end{proof}
\vspace{-0.4em}

\noindent\textbf{Proof of Proposition~\ref{prop:entry}.}
Fix a layer, a head, and a suffix position $j$. Let $U_j$ be the positions up to and including $j$ outside the edited span, which are the prefix and the suffix positions up to $j$. When the cache was built, $j$ attended to $U_j\cup X_{\rm old}$, and under full recomputation it attends to $U_j\cup X_{\rm new}$. Lemma~\ref{lem:mixture} with the partition into the edited span and $U_j$ gives
\begin{align*}
o^0_j&=\beta_j\,\bar v^{\rm old}_j+(1-\beta_j)\,\bar v^0_j,\\
o^\star_j&=\alpha_j\,\bar v^{\rm new}_j+(1-\alpha_j)\,\bar v^\star_j,
\end{align*}
and subtracting the first line from the second yields Eq.~\ref{eq:first-layer}, with $\beta_j=0$ for an insertion and $\alpha_j=0$ for a deletion. In the first layer, both computations take the token embeddings as input, so every position of $U_j$ has the same unrotated query and key and the same value in both, and the score of $u\in U_j$ depends only on the two tokens and the distance $p_j-p_u$. The edit moves a suffix position and $j$ by the same amount and moves $j$ away from a prefix position by $m=|X_{\rm new}|-|X_{\rm old}|$. The attention over $U_j$ renormalized to $U_j$, and with it $\bar v^\star_j$, therefore depends on the edit only through $m$. For $m=0$ the scores and values over $U_j$ coincide, so $\bar v^\star_j=\bar v^0_j$. \qed
\vspace{0.2em}

\vspace{0.3em}
\noindent\textbf{Proof of Proposition~\ref{prop:read}.}
We prove Eq.~\ref{eq:read-bound} with $\kappa=\max\big(e^{2\varepsilon},\,2\varphi(\varepsilon)\|q\|V/\sqrt d\big)$, where $\varepsilon=\|q\|\max_u\|k^\star_u-k_u\|/\sqrt d$, $\varphi$ is as in Lemma~\ref{lem:softmax}, and $V=\max_u\|v^\star_u-o^\star\|$. The bound holds for staleness of any size, and $\kappa$ tends to $\max(1,2\|q\|V/\sqrt d)$ as the staleness vanishes. Write $s^\star_u=q^\top k^\star_u/\sqrt d$, $s_u=q^\top k_u/\sqrt d$, $A^\star=\mathrm{softmax}(s^\star)$, $A=\mathrm{softmax}(s)$, and $\delta_u=s_u-s^\star_u$, so that $|\delta_u|\le\|q\|\,\|k^\star_u-k_u\|/\sqrt d\le\varepsilon$. Then
\begin{equation*}
o^\star-o=\sum_u A_u\big(v^\star_u-v_u\big)+\sum_u\big(A^\star_u-A_u\big)v^\star_u .
\end{equation*}
By Lemma~\ref{lem:softmax}(i), the first sum has norm at most $\sum_uA_u\|v^\star_u-v_u\|\le e^{2\varepsilon}\sum_uA^\star_u\|v^\star_u-v_u\|$. Since $\sum_u(A^\star_u-A_u)=0$, the second sum equals $\sum_u(A^\star_u-A_u)(v^\star_u-o^\star)$, and by Lemma~\ref{lem:softmax}(ii) its norm is at most
\begin{align*}
\|A^\star-A\|_1\,V&\le 2\varphi(\varepsilon)V\sum_uA^\star_u|\delta_u|\\
&\le\frac{2\varphi(\varepsilon)\|q\|V}{\sqrt d}\sum_uA^\star_u\|k^\star_u-k_u\| .
\end{align*}
Adding the two bounds gives Eq.~\ref{eq:read-bound}. \qed

\begin{proposition}[Across layers]
\label{prop:layers}
In a model with $\Lambda$ layers, let $n$ be the final prompt token, which generation recomputes over the cached positions $u<n$, and $e_\ell=\|h^{\star,\ell}_n-h^\ell_n\|$ the difference of its hidden states after layer $\ell$ between full recomputation and generation from the repaired cache, with $e_0=0$. Assume that $\mathrm{N}$ is $\lambda$-Lipschitz on the hidden states that occur and $\mathrm{MLP}^\ell$ is $\mu_\ell$-Lipschitz. Then
\begin{equation*}
e_\Lambda\le\sum_{\ell=1}^{\Lambda}C_\ell\sum_h\sum_{u<n}A^{\star,\ell,h}_{n\to u}\,\|\Delta^{\ell,h}_u\|,
\end{equation*}
where $A^{\star,\ell,h}_{n\to u}$ is the attention of $n$ under full recomputation and the constants $C_\ell$, given in the proof, depend on the weight norms, $\lambda$, $\mu_\ell$, and the quantities of Proposition~\ref{prop:read}.
\end{proposition}
\begin{proof}
Fix a layer $\ell$ and a head, and let $q^\star,q$ be the queries of $n$ in the two computations. Then $\|q^\star-q\|\le\|W_Q\|\lambda e_{\ell-1}$, and the key and value of $n$ itself differ by at most $(\|W_K\|+\|W_V\|)\lambda e_{\ell-1}$. Write $o(q;K,V)$ for the output of the head. Split
\begin{align*}
o^\star-o={}&\big[o(q^\star;K^\star,V^\star)-o(q^\star;K,V)\big]\\
&+\big[o(q^\star;K,V)-o(q;K,V)\big].
\end{align*}
The first bracket is bounded by Proposition~\ref{prop:read} with the query $q^\star$, whose attention over the fully recomputed cache is $A^{\star,\ell,h}_{n\to u}$, and the term of $n$ itself is at most $\kappa_{\ell,h}(\|W_K\|+\|W_V\|)\lambda e_{\ell-1}$. In the second bracket the keys and values are the same and the scores differ by $\delta_u=(q^\star-q)^\top k_u/\sqrt d$, with $|\delta_u|\le\|q^\star-q\|K_{\ell,h}/\sqrt d$ and $K_{\ell,h}=\max_u\|k_u\|$. As in the proof of Proposition~\ref{prop:read}, Lemma~\ref{lem:softmax}(ii) bounds it by $2\varphi(\varepsilon'_{\ell,h})V'_{\ell,h}K_{\ell,h}\|q^\star-q\|/\sqrt d$, where $\varepsilon'_{\ell,h}=\max_u|\delta_u|$ and $V'_{\ell,h}=\max_u\|v_u-o(q;K,V)\|$. Hence $\|o^\star-o\|\le\kappa_{\ell,h}\Sigma_{\ell,h}+\gamma_{\ell,h}e_{\ell-1}$, with $\Sigma_{\ell,h}=\sum_{u<n}A^{\star,\ell,h}_{n\to u}\|\Delta^{\ell,h}_u\|$ and
\begin{align*}
\gamma_{\ell,h}=\lambda\Big(&\kappa_{\ell,h}\big(\|W_K\|+\|W_V\|\big)\\
&+2\varphi(\varepsilon'_{\ell,h})V'_{\ell,h}K_{\ell,h}\|W_Q\|/\sqrt d\,\Big).
\end{align*}
The norm of a concatenation is at most the sum of the norms, so $\|\tilde h^{\star,\ell}_n-\tilde h^\ell_n\|\le e_{\ell-1}+\|W^\ell_O\|\sum_h\|o^{\star,\ell,h}_n-o^{\ell,h}_n\|$, and the MLP block multiplies this difference by at most $1+\mu_\ell\lambda$. Hence $e_\ell\le a_\ell e_{\ell-1}+b_\ell\sum_h\kappa_{\ell,h}\Sigma_{\ell,h}$ with
\begin{align*}
a_\ell&=(1+\mu_\ell\lambda)\big(1+\|W^\ell_O\|\textstyle\sum_h\gamma_{\ell,h}\big),\\
b_\ell&=(1+\mu_\ell\lambda)\|W^\ell_O\| .
\end{align*}
Unrolling from $e_0=0$ gives the claim with $C_\ell=b_\ell\max_h\kappa_{\ell,h}\prod_{m=\ell+1}^{\Lambda}a_m$.
\end{proof}
\vspace{0.2em}

\vspace{0.3em}
\noindent\textbf{Proof of Corollary~\ref{cor:path}.}
Replay recomputes only the positions in $T$, so for $u\notin T$ the cached key and value, and hence $\Delta_u$, are those of $\cache_0$. The attention $A^\star_u$ of full recomputation does not depend on the repair. The sum $\sum_{u\notin T}A^\star_u\|\Delta_u\|$ equals the total $\sum_uA^\star_u\|\Delta_u\|$ minus $\sum_{u\in T}A^\star_u\|\Delta_u\|$, so minimizing it over $|T|=B$ amounts to maximizing a sum of $B$ nonnegative terms, which the $B$ largest terms attain. \qed
\vspace{0.2em}

\vspace{0.3em}
\noindent\textbf{Read and full-recomputation attention.}
Read (Sec.~\ref{sec:method}) is computed from the attention $A^{\ell,h}_{n\to u}(\cache_1)$ of the final prompt token on the entry-repaired cache, while Corollary~\ref{cor:path} weights positions by $A^{\star,\ell,h}_{n\to u}$. Both attentions range over the positions $u\le n$ of $X'$, and their scores differ by $\delta^{\ell,h}_u=(q^\top k_u-q^{\star\top}k^\star_u)/\sqrt d$, where $q$ and $k_u$ come from $\cache_1$ and $q^\star$ and $k^\star_u$ from full recomputation. With $\bar\varepsilon=\max_{\ell\in\mathcal{L},h,u}|\delta^{\ell,h}_u|$, Lemma~\ref{lem:softmax}(i) gives $e^{-2\bar\varepsilon}A^{\star,\ell,h}_{n\to u}\le A^{\ell,h}_{n\to u}(\cache_1)\le e^{2\bar\varepsilon}A^{\star,\ell,h}_{n\to u}$ in every head of every read layer. Averaging over heads, layers, and the window $[i-c,i+c]$ keeps both inequalities, so the pooled read $\overline{\readop}(i)$ lies within a factor $e^{\pm2\bar\varepsilon}$ of the same statistic $\overline{\readop}^\star(i)$ computed from $A^\star$. Hence $\overline{\readop}^\star(i)>e^{4\bar\varepsilon}\,\overline{\readop}^\star(i')$ implies $\overline{\readop}(i)>\overline{\readop}(i')$, and read orders any two positions as full-recomputation attention does once their attention differs by more than this factor, and on MQuAKE the two rank positions with a median correlation of .91--.98 (App.~\ref{app:read-entry}).

\vspace{0.3em}
\noindent\textbf{Proof of Proposition~\ref{prop:order}.}
Replaying an interval recomputes its tokens, in order, from the cache at the positions before each token, and writes their states back. (i) Consider the replay of $I_a$ in increasing order. The positions before it are the prefix and the edited span, which the replay never changes, suffix positions outside $T$, which are never replayed, and $I_1,\dots,I_{a-1}$, which have been replayed and are not replayed again, so all of them hold their final states. The tokens of $I_a$ before a position $i\in I_a$ are recomputed earlier in the same replay, and later replays write only positions after $I_a$. Each $i\in I_a$ is therefore recomputed from the final states of all positions before it, which is $\widehat{\cache}_i=F_i(\widehat{\cache})$, and replaying $I_a$ again reads the same states and reproduces the same values. (ii) Any other order contains $a<b$ with $I_b$ replayed before $I_a$. When a token $i\in I_b$ is recomputed, the positions of $I_a$ precede it and have not been replayed, and their states are overwritten when $I_a$ is replayed later. \qed

\begin{lemma}[Single-pass replay]
\label{lem:single}
Place the tokens of $T$ at their positions in one forward pass over the cache, and let each token $i\in T$ attend at every layer to the cached states of the positions $u<i$ outside $T$ and to the in-pass states of the positions $u\le i$ in $T$. The pass computes exactly the states of replay in increasing order.
\end{lemma}
\begin{proof}
By induction over layers. The inputs of the first layer are the token embeddings and agree. Suppose that the layer-$(\ell-1)$ states of all $i\in T$ agree with those of increasing-order replay. At layer $\ell$, the query, key, and value of each $i\in T$ are computed from its layer-$(\ell-1)$ state at the same position and agree. Under increasing-order replay, when $i$ is recomputed, the positions $u<i$ outside $T$ hold their cached states and the positions $u\le i$ in $T$ hold the states computed in earlier intervals or earlier in the same interval, and the mask exposes exactly these states to $i$ in the pass, with the same keys and values by the induction hypothesis. The attention outputs of $i$, and hence its layer-$\ell$ states, agree.
\end{proof}

\subsection{Attention to the Edited Text by Layer}
\label{app:layers}

Tab.~\ref{tab:app-layers} measures, at every layer, the attention that each downstream position pays to the edited text, averaged over heads. The edited text is the new text under full recomputation for insertion and replacement and the removed text in the original prompt for deletion (Proposition~\ref{prop:entry}). The entry accounts for the largest share in the first layers, and the consuming records account for a growing share in the middle and upper layers. The entry holds 0.6\% of the downstream positions but accounts for 17--28\% of the first-layer attention to the edited text, and the consuming records, another 0.6\%, account for up to 13\% at their peak layer, 5--23 times their share.

\begin{table}[h]
\centering
\small
\setlength{\tabcolsep}{2.2pt}
\begin{tabular}{llcccccc}
\toprule
& & \multicolumn{3}{c}{Entry} & \multicolumn{3}{c}{Consuming records} \\
\cmidrule(lr){3-5}\cmidrule(lr){6-8}
& & layer 1 & first & last & first & middle & peak (layer) \\
\midrule
\multirow{3}{*}{Qwen} & Ins. & .221 & .169 & .047 & .005 & .011 & .037 (20) \\
& Del. & .232 & .184 & .058 & .006 & .014 & .042 (17) \\
& Rep. & .283 & .220 & .058 & .021 & .036 & .134 (17) \\
\midrule
\multirow{3}{*}{Llama} & Ins. & .197 & .148 & .067 & .006 & .014 & .029 (14) \\
& Del. & .170 & .160 & .070 & .008 & .019 & .045 (14) \\
& Rep. & .182 & .182 & .091 & .018 & .035 & .077 (14) \\
\bottomrule
\end{tabular}
\caption{Share of the downstream attention to the edited text that comes from the entry and from the consuming records, on MQuAKE (663 prompts per row). Each region holds 0.6\% of the downstream positions. First, middle, and last are the thirds of the layers, and peak is the layer where the consuming records account for the largest share.}
\label{tab:app-layers}
\end{table}

In the first layers, the entry accounts for much of the attention to the edited text, and \epcr{} repairs it directly instead of scoring it. The consuming records account for their largest share in the middle and upper layers, whose queries the cache does not store, but they share the edited content, which the input embeddings expose without a forward pass or stale states. When the consuming records repeat the edited content, reach finds the positions that the upper layers connect to the edit, as Sec.~\ref{sec:mechanism} shows.

\subsection{Read and Entry Repair}
\label{app:read-entry}

Full recomputation gives the attention $A^\star$ of Corollary~\ref{cor:path}, so it can be compared with read. On 200 MQuAKE prompts per setting at a 4.8\% budget, read ranks downstream positions nearly as $A^\star$ does, with a median rank correlation of .91--.98 even on the stale cache.

Entry repair acts through the states that read the entry, since the final prompt token rarely reads it directly. Without entry repair, \epcr{} falls 11--19 points behind on deletion and replacement, as Tab.~\ref{tab:mechanism} and Tab.~\ref{tab:app-mechanism} show. Replaying all downstream positions except the stale entry still lowers match-full to .72--.85 on deletion and replacement, while insertion stays at .96--.97 (663 prompts per setting). Proposition~\ref{prop:entry} accounts for this route, since every later state inherits the staleness of the entry through the last term of Eq.~\ref{eq:first-layer}, and \epcr{} therefore repairs the entry outright instead of scoring it.

\section{Experimental Setup}
\label{app:setup}

\subsection{Datasets}
\label{app:data}

\noindent\textbf{MQuAKE.}
MQuAKE~\citep{zhong2023mquake} is a multi-hop knowledge-editing benchmark built from Wikidata. Each case pairs a chain of facts with a counterfactual edit of one fact and with multi-hop questions whose answers change under the edit. We use the 663 single-edit cases of MQuAKE-CF-3k-v2 in which a later fact of the chain builds on the edited one. The prompt lists the facts of each case as subject, relation, and object records among the facts of other cases and ends with a traversal instruction and the question. Insertion, deletion, and replacement edit the same fact of each case.

\vspace{0.3em}
\noindent\textbf{RippleEdits.}
RippleEdits~\citep{cohen2024ripple} tests whether an edit propagates to the facts that depend on it, pairing each counterfactual edit with questions that compose the edited fact with another fact. We use its 861 compositional cases, list their facts in the same record format, and apply the three operations to the edited fact as on MQuAKE. Prompts of both datasets span 5.5k--6.3k tokens.

\vspace{0.3em}
\noindent\textbf{Position-controlled data.}
No public benchmark controls where the consuming fact sits in the prompt, so we build one from templates. We construct prompts where a prefix specifies a route key and a later table maps both old and new keys to access codes. The model retrieves the current code after a key insertion, deletion, or replacement. With unrelated notes as background, we vary only the table position (50, 70, 90, or 96--99\%) within 5.4k--11.7k-token prompts.

\vspace{0.3em}
\noindent\textbf{LongBench.}
LongBench~\citep{bai2024longbench} is a long-context benchmark. We take the documents of four of its QA tasks, MultiFieldQA-en, 2WikiMQA, HotpotQA, and MuSiQue. Each document holds a record with a numeric code that the question asks for, and the edit replaces this code, so the answer is read from the edited record itself. This gives 493 prompts of at most 16k tokens.

\subsection{Metrics}
\label{app:metrics}

\noindent\textbf{Match-full.}
Edited-cache repair asks the repaired cache to generate what full recomputation generates, and match-full measures exactly this. For a prompt $s$ and a method $m$, let $y_{s,m}$ be the answer extracted from the generation of $m$, the first answer line on MQuAKE, and $y_{s,\mathrm{full}}$ that of full recomputation on the same edited prompt, both with leading and trailing whitespace removed. The primary metric is exact agreement,
\begin{equation}
\mathrm{MatchFull}(s,m)=\mathbf{1}\big[y_{s,m}=y_{s,\mathrm{full}}\big],
\end{equation}
averaged over prompts. It is 1 for full recomputation by definition. Because the reference is the model's own output on the edited prompt, match-full charges a method only for errors of the repair, not for errors the model also makes with a fully recomputed cache. Both generations decode greedily in bfloat16, in the same process and on the same edited prompt.

\vspace{0.3em}
\noindent\textbf{Edit-adopted subset.}
Some prompts are answered with the pre-edit fact even by full recomputation. The lower blocks of Tab.~\ref{tab:main} and Tab.~\ref{tab:app-more} keep the prompts on which full recomputation produces the edited answer, where the edit changes the output and repair is necessary.

\vspace{0.3em}
\noindent\textbf{Answer accuracy.}
Match-full is the primary metric. Tab.~\ref{tab:app-accuracy} also counts a generation as correct when it gives the edited answer under any name that MQuAKE lists for it. On all MQuAKE prompts at a 4.8\% budget, \epcr{} answers .62--.73 correctly, close to the .64--.74 of full recomputation, and outperforms every baseline in every setting.

\begin{table}[h]
\centering
\small
\setlength{\tabcolsep}{3pt}
\begin{tabular}{@{}lcccccc@{}}
\toprule
& \multicolumn{3}{c}{Qwen} & \multicolumn{3}{c}{Llama} \\
\cmidrule(lr){2-4}\cmidrule(lr){5-7}
Method & Ins. & Del. & Rep. & Ins. & Del. & Rep. \\
\midrule
Full recomputation & .641 & .640 & .641 & .739 & .741 & .741 \\
\midrule
PIE & .103 & .186 & .030 & .118 & .293 & .041 \\
Entry & .103 & .187 & .030 & .116 & .309 & .041 \\
Tail & .140 & .175 & .050 & .220 & .336 & .101 \\
CacheBlend & .121 & .213 & .107 & \underline{.363} & .463 & .173 \\
ProphetKV & \underline{.258} & \underline{.563} & \underline{.293} & .169 & \underline{.564} & \underline{.222} \\
\epcr{} & \textbf{.638} & \textbf{.632} & \textbf{.620} & \textbf{.680} & \textbf{.725} & \textbf{.680} \\
\bottomrule
\end{tabular}
\caption{Answer accuracy on MQuAKE (663 prompts per column, 4.8\% budget).}
\label{tab:app-accuracy}
\end{table}

\vspace{-0.2em}
\noindent\textbf{Cost.}
Two quantities measure what a repair costs. The replay ratio is the share of the edited prompt that a repair recomputes. Update time is the wall-clock time to build the repaired cache, measured with CUDA synchronization, and excludes the prefill of the original prompt and generation.

\subsection{Baselines}
\label{app:baselines}

No method sees full-recomputation states, the positions of the consuming records, or the answer.

\vspace{0.3em}
\noindent\textbf{Full recomputation} keeps the cache before the edit and recomputes every token from the edit onward, as in PIE~\citep{pie}, and defines the reference.

\vspace{0.3em}
\noindent\textbf{PIE}~\citep{pie} reuses the unchanged cache, encodes the new tokens, and rotates the keys of the shifted suffix to their new positions. Every other method starts from its cache.

\vspace{0.3em}
\noindent\textbf{Entry} replays the 32 tokens after the edit.

\vspace{0.3em}
\noindent\textbf{Tail} replays the last $B$ tokens of the prompt, which hold the question.

\vspace{0.3em}
\noindent\textbf{CacheBlend}~\citep{yao2025cacheblend} follows the method of its paper and scores each position by how far its cached keys and values deviate from those recomputed on the edited prompt.

\vspace{0.3em}
\noindent\textbf{ProphetKV}~\citep{wang2026prophetkv} follows the method of its paper and scores positions by the attention that the question pays to them. 

CacheBlend and ProphetKV were designed to compose documents that are prefilled separately, so we adapt them to an edited cache. Like \epcr{}, both replay windows around their highest-scoring positions in causal order.

\vspace{0.3em}
\noindent\textbf{\epcr{}} follows Sec.~\ref{sec:method}.

\vspace{-0.3em}
\subsection{Implementation}
\label{app:impl}

\noindent\textbf{Single-pass replay.}
Left-to-right replay of intervals $I_1<\dots<I_k$ gives each selected token the unselected cached states before it and the recomputed states of the selected tokens before it. One forward pass over all selected tokens, placed at their own positions over the full cache with a mask that exposes exactly these states, computes the same states layer by layer (Lemma~\ref{lem:single}).

\vspace{0.3em}
\noindent\textbf{Hardware.}
Experiments run on single GPUs (RTX A6000, RTX 6000 Ada or L40S), and all timing runs on an RTX A6000.

\vspace{-0.5em}
\section{Additional Results}
\label{app:results}

\vspace{-0.2em}
\subsection{MQuAKE}
\label{app:mquake-results}

Tab.~\ref{tab:app-more} repeats Tab.~\ref{tab:main} at a 2\% budget. \epcr{} still leads every baseline in every setting, and by a wider margin on the edit-adopted subset, so its advantage does not depend on a generous budget.

\vspace{-0.5em}
\begin{table}[h]
\centering
\small
\setlength{\tabcolsep}{4pt}
\begin{tabular}{lcccccc}
\toprule
& \multicolumn{3}{c}{Qwen} & \multicolumn{3}{c}{Llama} \\
\cmidrule(lr){2-4}\cmidrule(lr){5-7}
Method & Ins. & Del. & Rep. & Ins. & Del. & Rep. \\
\midrule
\multicolumn{7}{l}{\textit{All prompts}} \\
PIE & .397 & .514 & .348 & .284 & .493 & .232 \\
Entry & .398 & .516 & .350 & .284 & .513 & .231 \\
Tail & \underline{.452} & .507 & .374 & \underline{.437} & .535 & .306 \\
CacheBlend & .395 & .528 & .392 & .371 & .594 & \underline{.347} \\
ProphetKV & .445 & \underline{.760} & \underline{.486} & .347 & \underline{.644} & .309 \\
\epcr{} & \textbf{.781} & \textbf{.923} & \textbf{.870} & \textbf{.741} & \textbf{.876} & \textbf{.804} \\
\midrule
\multicolumn{7}{l}{\textit{Edit adopted}} \\
PIE & .153 & .291 & .047 & .154 & .393 & .053 \\
Entry & .153 & .287 & .047 & .152 & .414 & .053 \\
Tail & \underline{.207} & .273 & .085 & \underline{.305} & .451 & .139 \\
CacheBlend & .148 & .308 & .115 & .240 & .520 & \underline{.198} \\
ProphetKV & .200 & \underline{.671} & \underline{.254} & .207 & \underline{.586} & .147 \\
\epcr{} & \textbf{.729} & \textbf{.948} & \textbf{.819} & \textbf{.701} & \textbf{.881} & \textbf{.778} \\
\bottomrule
\end{tabular}
\caption{Match-full on MQuAKE at a 2\% budget, on all prompts and on the edit-adopted subset.}
\label{tab:app-more}
\end{table}

\vspace{-0.8em}
Tab.~\ref{tab:app-coverage} shows where the baselines fall short. \epcr{} covers the whole edit path on 98--99\% of prompts, while every baseline misses a segment on many prompts. ProphetKV often skips the entry, and CacheBlend covers the entry but misses the consuming records on most Qwen prompts and the question on about half of all prompts.

Tab.~\ref{tab:app-mechanism} repeats the analysis of Tab.~\ref{tab:mechanism} on Llama-3.1-8B, with the same conclusions. Repair succeeds once it covers the consuming states and the question, the entry matters after deletion and replacement, and left-to-right replay beats both other orders in every setting.

\vspace{-0.6em}
\begin{table}[h]
\centering
\small
\setlength{\tabcolsep}{4pt}
\begin{tabular}{lcccccc}
\toprule
& \multicolumn{3}{c}{Qwen} & \multicolumn{3}{c}{Llama} \\
\cmidrule(lr){2-4}\cmidrule(lr){5-7}
Method & Entry & Cons. & All & Entry & Cons. & All \\
\midrule
Entry & \textbf{1.00} & .000 & .000 & \textbf{1.00} & .000 & .000 \\
Tail & .000 & .000 & .000 & .000 & .000 & .000 \\
CacheBlend & \textbf{1.00} & .332 & .119 & \textbf{1.00} & \underline{.898} & .451 \\
ProphetKV & \underline{.645} & \underline{.955} & \underline{.629} & \underline{.579} & .707 & \underline{.473} \\
\epcr{} & \textbf{1.00} & \textbf{.988} & \textbf{.988} & \textbf{1.00} & \textbf{.984} & \textbf{.984} \\
\bottomrule
\end{tabular}
\caption{Share of MQuAKE prompts whose replay covers the entry, the consuming records, and the whole edit path (4.8\% budget).}
\label{tab:app-coverage}
\end{table}

\vspace{-0.6em}
\begin{table}[h]
\centering
\small
\setlength{\tabcolsep}{4pt}
\begin{tabular}{@{}lccc@{\hspace{8pt}}ccc@{}}
\toprule
& \multicolumn{3}{c}{Repaired} & \multicolumn{3}{c}{Llama} \\
\cmidrule(lr){2-4}\cmidrule(lr){5-7}
Policy & E & C & Q & Ins. & Del. & Rep. \\
\midrule
PIE & & & & .282 & .484 & .231 \\
Entry & \checkmark & & & .281 & .505 & .229 \\
Tail & & & \checkmark & .428 & .528 & .303 \\
Known positions$^\dagger$ & \checkmark & \checkmark & & .284 & .727 & .418 \\
\quad + question & \checkmark & \checkmark & \checkmark & .920 & .941 & .932 \\
\epcr{} w/o entry repair & & \checkmark & \checkmark & .910 & .825 & .722 \\
\epcr{} & \checkmark & \checkmark & \checkmark & .900 & .943 & .908 \\
\midrule
\multicolumn{7}{@{}l}{\textit{Same selection, different replay order}} \\
\multicolumn{4}{@{}l}{right to left from $\cache_0$, entry last} & .676 & .697 & .498 \\
\multicolumn{4}{@{}l}{entry first, windows separately} & .671 & .837 & .652 \\
\multicolumn{4}{@{}l}{entry first, left to right} & .900 & .944 & .917 \\
\bottomrule
\end{tabular}
\caption{Tab.~\ref{tab:mechanism} on Llama-3.1-8B, with the same policies and budget. $^\dagger$Uses the annotated record positions.}
\label{tab:app-mechanism}
\end{table}

Tab.~\ref{tab:app-selector} separates the two factors of the path weight $A^\star_u\|\Delta_u\|$ in Corollary~\ref{cor:path}, with read for $A^\star_u$ and reach for $\|\Delta_u\|$, and shows that the two signals complement each other. Under tight budgets, reach focuses replay on edit-relevant states and improves match-full over read alone by up to 21 points. Reach alone, however, lacks relevance to the question and falls far behind at 4.8\%, so combining both signals gives a more robust selection across budgets. KV deviation alone, which measures only $\|\Delta_u\|$, is not enough either. Even with deviations from all layers, CacheBlend averages .640 on MQuAKE at 4.8\%, against .944 for \epcr{} in the same runs.

\begin{table}[h]
\centering
\small
\setlength{\tabcolsep}{4pt}
\begin{tabular}{@{}lcccccc@{}}
\toprule
& \multicolumn{3}{c}{Qwen} & \multicolumn{3}{c}{Llama} \\
\cmidrule(lr){2-4}\cmidrule(lr){5-7}
Selector & Ins. & Del. & Rep. & Ins. & Del. & Rep. \\
\midrule
\multicolumn{7}{@{}l}{\textit{4.8\% budget}} \\
Reach only & .422 & .633 & .633 & .290 & .594 & .440 \\
Read only & .958 & .964 & .961 & .897 & .937 & .897 \\
Reach $\times$ read & .962 & .967 & .964 & .900 & .947 & .911 \\
\midrule
\multicolumn{7}{@{}l}{\textit{1\% budget on Qwen, 2\% budget on Llama}} \\
Reach only & .404 & .587 & .522 & .299 & .590 & .406 \\
Read only & .401 & .519 & .357 & .561 & .721 & .495 \\
Reach $\times$ read & .415 & .591 & .511 & .630 & .787 & .701 \\
\bottomrule
\end{tabular}
\caption{Match-full on MQuAKE with windows ranked by reach alone, read alone, or their product, all with a 32-token entry (663 prompts per column).}
\label{tab:app-selector}
\end{table}

Tab.~\ref{tab:app-long} lists every method at 16k and 31k tokens. \epcr{} stays above .91 and leads every baseline, so the longer context does not erode the repair.

\begin{table}[h]
\centering
\small
\setlength{\tabcolsep}{4pt}
\begin{tabular}{@{}lcccccc@{}}
\toprule
& \multicolumn{3}{c}{Qwen} & \multicolumn{3}{c}{Llama} \\
\cmidrule(lr){2-4}\cmidrule(lr){5-7}
Method & Ins. & Del. & Rep. & Ins. & Del. & Rep. \\
\midrule
\multicolumn{7}{@{}l}{\textit{16k tokens}} \\
PIE & .456 & .605 & .483 & .240 & .448 & .226 \\
Tail & .591 & .618 & .514 & .454 & .507 & .330 \\
CacheBlend & .499 & .633 & .520 & \underline{.603} & .706 & .344 \\
ProphetKV & \underline{.736} & \underline{.908} & \underline{.795} & .392 & \underline{.819} & \underline{.471} \\
\epcr{} & \textbf{.949} & \textbf{.949} & \textbf{.953} & \textbf{.916} & \textbf{.938} & \textbf{.943} \\
\midrule
\multicolumn{7}{@{}l}{\textit{31k tokens}} \\
PIE & .454 & .637 & .516 & .320 & .516 & .302 \\
Tail & .608 & .646 & .555 & .519 & .564 & .406 \\
CacheBlend & .463 & .644 & .516 & \underline{.650} & .698 & .419 \\
ProphetKV & \underline{.775} & \underline{.911} & \underline{.819} & .551 & \underline{.851} & \underline{.588} \\
\epcr{} & \textbf{.956} & \textbf{.974} & \textbf{.959} & \textbf{.914} & \textbf{.956} & \textbf{.943} \\
\bottomrule
\end{tabular}
\caption{Match-full on MQuAKE at 16k and 31k tokens (4.8\% budget).}
\label{tab:app-long}
\end{table}

Tab.~\ref{tab:app-examples} gives three replacements on which every baseline still returns pre-edit answer, while \epcr{} returns the edited one, as full recomputation does.

\begin{table}[h]
\centering
\small
\begin{tabular}{@{}ll@{}}
\toprule
\begin{tabular}[b]{@{}l@{}}Full recomputation\\and \epcr{}\end{tabular} & Every baseline \\
\midrule
\multicolumn{2}{@{}>{\raggedright\arraybackslash}p{\columnwidth}@{}}{\textit{Which country does the author of ``The Lost Symbol'' hold citizenship in?}} \\
United Kingdom & United States of America \\
\midrule
\multicolumn{2}{@{}>{\raggedright\arraybackslash}p{\columnwidth}@{}}{\textit{Where did the founder of the religion that George Weigel follows, come from?}} \\
Epworth & Bethlehem \\
\midrule
\multicolumn{2}{@{}>{\raggedright\arraybackslash}p{\columnwidth}@{}}{\textit{In which language was The Maze Runner authored?}} \\
Romanian & English \\
\bottomrule
\end{tabular}
\caption{MQuAKE replacements on Qwen2.5-7B, where every baseline returns the pre-edit answer.}
\label{tab:app-examples}
\end{table}

\vspace{-1em}
\subsection{Consuming Records under Aliases}
\label{app:alias}

To test whether reach depends on the surface form of the edit, each consuming record names the edited object by an alias from the dataset, such as USA for United States of America, so that it shares no token with the edited text. Tab.~\ref{tab:app-alias} shows that \epcr{} still leads every baseline in every column and stays at the level of the original prompts at the 4.8\% budget.

\begin{table}[h]
\centering
\small
\setlength{\tabcolsep}{4pt}
\begin{tabular}{@{}lcccccc@{}}
\toprule
& \multicolumn{3}{c}{Qwen} & \multicolumn{3}{c}{Llama} \\
\cmidrule(lr){2-4}\cmidrule(lr){5-7}
Method & Ins. & Del. & Rep. & Ins. & Del. & Rep. \\
\midrule
\multicolumn{7}{l}{\textit{4.8\% budget}} \\
PIE & .549 & .694 & .597 & .576 & .729 & .618 \\
Entry & .549 & .729 & .597 & .576 & .743 & .632 \\
Tail & \underline{.792} & .729 & .778 & \underline{.882} & .764 & \underline{.778} \\
CacheBlend & .569 & .729 & .604 & .757 & .771 & .618 \\
ProphetKV & .722 & \underline{.868} & \underline{.840} & .743 & \underline{.868} & .750 \\
\epcr{} & \textbf{.965} & \textbf{.944} & \textbf{.965} & \textbf{.938} & \textbf{.965} & \textbf{.951} \\
\midrule
\multicolumn{7}{l}{\textit{2\% budget}} \\
PIE & .549 & .694 & .597 & .576 & .729 & .618 \\
Entry & .549 & .729 & .597 & .576 & .743 & .632 \\
Tail & \underline{.799} & .743 & \underline{.757} & \underline{.882} & .778 & \underline{.792} \\
CacheBlend & .549 & .708 & .590 & .694 & .750 & .611 \\
ProphetKV & .660 & \underline{.847} & \underline{.757} & .750 & \underline{.833} & .722 \\
\epcr{} & \textbf{.826} & \textbf{.917} & \textbf{.944} & \textbf{.924} & \textbf{.951} & \textbf{.951} \\
\bottomrule
\end{tabular}
\caption{Match-full on MQuAKE with the consuming records naming the edited object by an alias.}
\label{tab:app-alias}
\end{table}

\vspace{-0.8em}
\subsection{Long Conversations}
\label{app:locomo}

LoCoMo~\citep{maharana2024locomo} moves the edit into long, natural dialogue, which agents keep as memory~\citep{tian2026injecmem}. Its ten multi-session conversations span 11k--21k tokens, and each question is annotated with the turns that answer it. For each question we edit its first evidence turn in place, by an insertion, a deletion, or a replacement of the answer phrase, and ask the question after the whole conversation. The edited turn reaches the question only through the conversation's own references across sessions. Tab.~\ref{tab:app-locomo} shows that staleness matters in these conversations as well, since position repair alone reproduces full recomputation on only about half of the questions, while \epcr{} is first in every column.

\begin{table}[h]
\centering
\small
\setlength{\tabcolsep}{4pt}
\begin{tabular}{@{}lcccccc@{}}
\toprule
& \multicolumn{3}{c}{Qwen} & \multicolumn{3}{c}{Llama} \\
\cmidrule(lr){2-4}\cmidrule(lr){5-7}
Method & Ins. & Del. & Rep. & Ins. & Del. & Rep. \\
\midrule
PIE & .525 & .450 & .508 & .475 & .425 & .375 \\
Entry & .575 & .483 & .658 & .517 & .450 & .567 \\
Tail & \underline{.833} & \underline{.767} & .625 & \underline{.808} & .550 & .450 \\
CacheBlend & .642 & .608 & .700 & .750 & \underline{.700} & \underline{.758} \\
ProphetKV & .558 & .458 & \underline{.708} & .533 & .500 & .650 \\
\epcr{} & \textbf{.925} & \textbf{.892} & \textbf{.892} & \textbf{.867} & \textbf{.800} & \textbf{.867} \\
\bottomrule
\end{tabular}
\caption{Match-full on LoCoMo (120 questions per column, 4.8\% budget).}
\label{tab:app-locomo}
\end{table}

\begin{figure*}[t]
\centering
\includegraphics[width=0.8\textwidth]{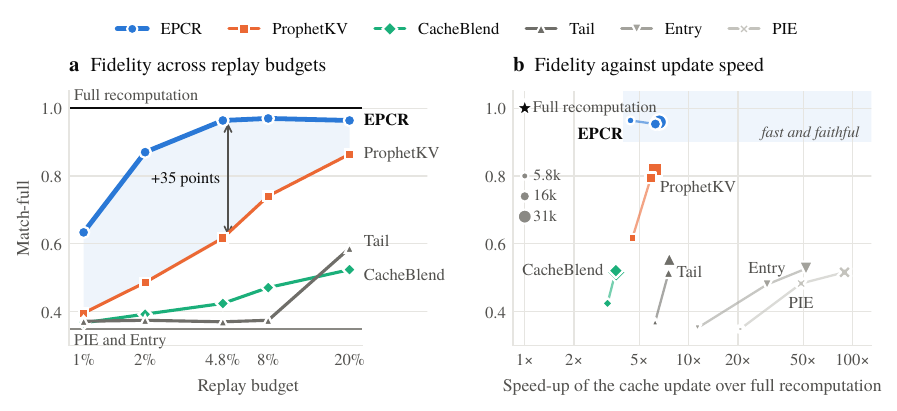}
\vspace{-0.6em}
\caption{Fidelity and update speed on MQuAKE replacement with Qwen2.5-7B. (a) Match-full across replay budgets. (b) Match-full against the speed-up of the cache update over full recomputation at a 4.8\% budget on one RTX A6000 GPU, with markers growing with context length.}
\label{fig:tradeoff}
\end{figure*}

\vspace{-0.8em}
\subsection{Generalization to Other Models}
\label{app:models}

Tab.~\ref{tab:app-models} repeats Tab.~\ref{tab:main} on a newer model, Qwen3-8B-Base~\citep{yang2025qwen3}, and a larger one, Qwen2.5-14B-Instruct~\citep{yang2024qwen25}, with the same prompts, budget, and methods. On both, \epcr{} reproduces full recomputation on 93--97\% of prompts and leads every baseline in every setting, by a wider margin on the edit-adopted subset. Stale caches hurt the larger model more. On Qwen2.5-14B, position repair alone falls to .125 on replacement, and full recomputation adopts the edit on 87\% of prompts, against 64\% on Qwen2.5-7B.

\vspace{-0.3em}
\begin{table}[h]
\centering
\small
\setlength{\tabcolsep}{5pt}
\begin{tabular}{@{}lcccccc@{}}
\toprule
& \multicolumn{3}{c}{Qwen3-8B-Base} & \multicolumn{3}{c}{Qwen2.5-14B} \\
\cmidrule(lr){2-4}\cmidrule(lr){5-7}
Method & Ins. & Del. & Rep. & Ins. & Del. & Rep. \\
\midrule
\multicolumn{7}{@{}l}{\textit{All prompts}} \\
PIE & .370 & .614 & .365 & .222 & .365 & .125 \\
Entry & .371 & .646 & .363 & .222 & .398 & .130 \\
Tail & .546 & .686 & .440 & \underline{.451} & .398 & .175 \\
CacheBlend & \underline{.576} & .701 & \underline{.465} & .228 & .392 & .133 \\
ProphetKV & .475 & \underline{.750} & .445 & .442 & \underline{.831} & \underline{.505} \\
\epcr{} & \textbf{.931} & \textbf{.938} & \textbf{.952} & \textbf{.970} & \textbf{.968} & \textbf{.946} \\
\midrule
\multicolumn{7}{@{}l}{\textit{Edit adopted}} \\
PIE & .135 & .475 & .063 & .161 & .293 & .023 \\
Entry & .138 & .523 & .061 & .159 & .328 & .023 \\
Tail & .331 & .567 & .159 & \underline{.385} & .333 & .073 \\
CacheBlend & \underline{.382} & .597 & \underline{.212} & .163 & .322 & .026 \\
ProphetKV & .252 & \underline{.657} & .172 & .373 & \underline{.825} & \underline{.449} \\
\epcr{} & \textbf{.930} & \textbf{.951} & \textbf{.949} & \textbf{.983} & \textbf{.984} & \textbf{.941} \\
\bottomrule
\end{tabular}
\caption{Match-full on MQuAKE with Qwen3-8B-Base and Qwen2.5-14B-Instruct (4.8\% budget).}
\label{tab:app-models}
\end{table}

\vspace{-1em}
\subsection{Sequences of Edits}
\label{app:multi}

Edits often arrive one after another, and each repair then starts from a cache that an earlier repair left behind. MQuAKE contains cases with two, three, and four edits along one reasoning chain. We place every edited record in its pre-edit form, apply the edits one at a time in chain order, and repair each step on the cache left by the previous repair, so any error a repair leaves carries into the next step. Tab.~\ref{tab:app-multi} reports the last step. \epcr{} leads every baseline at every step and stays at or above .93 throughout, so its repairs compose without accumulating error.

\begin{table}[h]
\centering
\small
\setlength{\tabcolsep}{6pt}
\begin{tabular}{lccc}
\toprule
Edits along the chain & 2 & 3 & 4 \\
Cases & 332 & 332 & 313 \\
\midrule
PIE & .711 & .599 & .661 \\
Entry & .720 & .627 & .661 \\
CacheBlend & .861 & .759 & .760 \\
ProphetKV & \underline{.916} & \underline{.898} & \underline{.907} \\
\epcr{} & \textbf{.949} & \textbf{.943} & \textbf{.958} \\
\bottomrule
\end{tabular}
\caption{Match-full after the last of a sequence of MQuAKE edits.}
\label{tab:app-multi}
\end{table}

\vspace{-0.8em}
\subsection{RippleEdits}
\label{app:ripple}

Tab.~\ref{tab:app-ripple} applies to RippleEdits the two checks that MQuAKE receives in Tab.~\ref{tab:app-more} and in the lower block of Tab.~\ref{tab:main}, a 2\% budget and the edit-adopted subset. \epcr{} leads on all three operations in both, so its RippleEdits result holds under a tighter budget and where repair is necessary.

\begin{table}[h]
\centering
\small
\setlength{\tabcolsep}{4pt}
\begin{tabular}{lcccccc}
\toprule
& \multicolumn{3}{c}{2\% budget} & \multicolumn{3}{c}{Edit adopted, 4.8\%} \\
\cmidrule(lr){2-4}\cmidrule(lr){5-7}
Method & Ins. & Del. & Rep. & Ins. & Del. & Rep. \\
\midrule
PIE & .344 & .846 & .365 & .369 & .871 & .343 \\
Entry & .345 & .905 & .366 & .370 & .927 & .346 \\
Tail & .454 & .837 & .430 & .430 & .846 & .406 \\
CacheBlend & .381 & .905 & \underline{.512} & .485 & .932 & .594 \\
ProphetKV & \underline{.554} & \underline{.943} & .477 & \underline{.661} & \underline{.983} & \underline{.626} \\
\epcr{} & \textbf{.786} & \textbf{.966} & \textbf{.746} & \textbf{.928} & \textbf{.996} & \textbf{.871} \\
\bottomrule
\end{tabular}
\caption{Match-full on RippleEdits with Qwen2.5-7B, at a 2\% budget and on the edit-adopted subset at 4.8\%.}
\label{tab:app-ripple}
\end{table}

\vspace{-0.8em}
\subsection{Repair before the Question Arrives}
\label{app:query}

Like ProphetKV, \epcr{} uses the question, but only in read. Position repair, entry repair, and reach can run as soon as the edit happens. For repair that must finish before the question arrives, we compute both selectors from the end of the context and append the question afterwards. Tab.~\ref{tab:app-query} shows that both selectors lose fidelity without the question, but \epcr{} still outperforms ProphetKV in all six settings, since its steps that do not need the question still contribute.

\begin{table}[h]
\centering
\small
\setlength{\tabcolsep}{4pt}
\begin{tabular}{@{}lcccccc@{}}
\toprule
& \multicolumn{3}{c}{Qwen} & \multicolumn{3}{c}{Llama} \\
\cmidrule(lr){2-4}\cmidrule(lr){5-7}
Method & Ins. & Del. & Rep. & Ins. & Del. & Rep. \\
\midrule
ProphetKV & .473 & .531 & .411 & .453 & .555 & .310 \\
\epcr{} & \textbf{.520} & \textbf{.604} & \textbf{.680} & \textbf{.477} & \textbf{.624} & \textbf{.507} \\
\bottomrule
\end{tabular}
\caption{Match-full on MQuAKE when both selectors attend from the end of the context, before the question arrives (663 $\times$ 3 questions per column, 4.8\% budget).}
\label{tab:app-query}
\end{table}

\vspace{-0.8em}
\subsection{Position-Controlled Data}
\label{app:position}

Tab.~\ref{tab:app-position} splits the Qwen2.5-Coder-7B results by the position of the consuming record. Only \epcr{} is unaffected by where the record sits. Tail recovers prompts only when the record falls inside its window at the end of the prompt, and ProphetKV drops when the record sits in the middle. The data is built as described in App.~\ref{app:data}.

\begin{table}[h]
\centering
\small
\setlength{\tabcolsep}{4pt}
\begin{tabular}{lccccccc}
\toprule
& \multicolumn{4}{c}{Record position} & \multicolumn{3}{c}{Operation} \\
Method & .50 & .70 & .90 & .96 & Ins. & Del. & Rep. \\
\midrule
Tail & .000 & .000 & .000 & .708 & .125 & .156 & .250 \\
CacheBlend & .333 & .375 & .333 & .208 & .344 & .000 & .594 \\
ProphetKV & .917 & .875 & 1.00 & 1.00 & .938 & .906 & 1.00 \\
\epcr{} & 1.00 & 1.00 & 1.00 & 1.00 & 1.00 & 1.00 & 1.00 \\
\bottomrule
\end{tabular}
\caption{Position-controlled data on Qwen2.5-Coder-7B. PIE and Entry are .000 throughout.}
\label{tab:app-position}
\end{table}

\vspace{-0.8em}
\subsection{Cache-Update Time}
\label{app:time}

Tab.~\ref{tab:time} in the main text times full recomputation, PIE, and the selective methods, and Tab.~\ref{tab:app-time} adds Entry and Tail. Both update the cache faster than \epcr{} but recover far fewer prompts, as Tab.~\ref{tab:main} shows, so speed alone does not make a repair useful. Fig.~\ref{fig:tradeoff} puts fidelity and update speed together, and \epcr{} is the only method that stays close to full recomputation while updating the cache several times faster.

\begin{table}[h]
\centering
\small
\setlength{\tabcolsep}{6pt}
\begin{tabular}{lccc}
\toprule
Update time (ms) & 5.8k & 16k & 31k \\
\midrule
Full recomputation & 841 & 2781 & 6462 \\
PIE & 41 & 57 & 72 \\
Entry & 74 & 93 & 124 \\
Tail & 135 & 369 & 848 \\
CacheBlend & 263 & 773 & 1789 \\
ProphetKV & 185 & 473 & 1040 \\
\epcr{} & 190 & 444 & 977 \\
\bottomrule
\end{tabular}
\caption{Cache-update time of every method (RTX A6000, Qwen2.5-7B, MQuAKE replacement).}
\label{tab:app-time}
\end{table}

\section*{Reproducibility \& Licenses}

All models and benchmarks are public. App.~\ref{app:data}--\ref{app:impl} describe the datasets, baselines, and implementation, and our repository contains all code and the scripts that run every experiment.

We release only code. The benchmarks are not redistributed, and the scripts download them from their original sources. MQuAKE~\citep{zhong2023mquake}, RippleEdits~\citep{cohen2024ripple}, and LongBench~\citep{bai2024longbench} are released under the MIT license, RepoBench~\citep{liu2023repobench} under CC BY 4.0, and LoCoMo~\citep{maharana2024locomo} under CC BY-NC 4.0. The Qwen models are released under Apache 2.0 and Llama-3.1-8B-Instruct under the Llama 3.1 Community License. All of them permit research use, and we use for research only.

\end{document}